%% file: main.tex
\documentclass[10pt,twocolumn,letterpaper]{article}

\usepackage[pagenumbers]{cvpr} %
\newif\ifwithappendix \withappendixfalse %

\input{preamble}

\usepackage{graphicx}
\usepackage{amsmath}
\usepackage{amssymb}
\usepackage{booktabs}
\usepackage{bigstrut}
\usepackage{array}
\usepackage{colortbl}
\usepackage{nicematrix}
\usepackage[T1]{fontenc}
\usepackage{wrapfig,lipsum}
\usepackage{booktabs}
\usepackage{rotating}
\usepackage{bigstrut}
\usepackage{multirow}
\usepackage{placeins}
\usepackage{gensymb}
\usepackage{xcolor}
\usepackage{soul}
\usepackage{makecell}
\makeatletter  %
\@namedef{ver@everyshi.sty}{}
\makeatother
\usepackage{tikz}
\usepackage{yfonts}
\usepackage{graphicx}
\usepackage{import}
\usepackage{pifont} %
\usepackage{fontawesome5} %
\usepackage{appendix}
\usepackage{hhline}
\usepackage{stfloats}
\usepackage{setspace}
\usepackage{bigstrut}
\usepackage{wasysym}
\usepackage{atbegshi,picture}   
\usepackage{mathtools}
\usepackage{docmute} %

\definecolor{cvprblue}{rgb}{0.21,0.49,0.74}
\definecolor{nvidiagreen}{HTML}{76B900}
\colorlet{formhoirow}{nvidiagreen!15} %
\usepackage[pagebackref,breaklinks,colorlinks,allcolors=nvidiagreen]{hyperref}
\newcommand{\boldparagraphstart}[1]{\vspace{1pt}\noindent \textbf{#1}}
\newcommand{\xmark}{\text{\ding{55}}}  %
\definecolor{darkgreen}{RGB}{0,127,0}
\definecolor{darkred}{RGB}{200,0,0}
\def\greencheckmark{\textcolor{darkgreen}{\checkmark}}
\def\redxmark{\textcolor{darkred}{\xmark}}
\DeclareRobustCommand{\orangehalfcircle}{\textcolor{orange!85!black}{\raisebox{0.59pt}{\scalebox{0.72}{\faAdjust}}}}

\newenvironment{myitem}{\begin{list}{$\bullet$}
{\setlength{\itemsep}{-0pt}
\setlength{\topsep}{0pt}
\setlength{\labelwidth}{5pt}
\setlength{\leftmargin}{10pt}
\setlength{\parsep}{-0pt}
\setlength{\itemsep}{0pt}
\setlength{\partopsep}{0pt}}}%
{\end{list}}

\def\confName{CVPR}
\def\confYear{2027}

\title{FORM-HOI: A Large-Scale 4D Dataset and Markerless Pipeline \\ for Human-Object Interactions}
\author{%
Daniel Zou\quad Shalin Jain\quad Xianghui Xie\quad Ziqiang Huang\quad Hang Qiu\quad Umar Iqbal\\
Jiefeng Li\quad Jingrui Yu\quad Chirag Majithia\quad Aleksandr Efitorov\quad Xinghao Zhu\quad Huihua Zhao\\
Jan Kautz\quad Yan Chang\quad Soha Pouya\quad Stan Birchfield\quad Hesam Rabeti\quad Bowen Wen\\[0.5em]
\nvidiaaffil}
\date{September 2026}

\begin{document}

\twocolumn[{%
\renewcommand\twocolumn[1][]{#1}%
\maketitle
\begin{center}
    \vspace{-30pt}
    \centering
    \captionsetup{type=figure}
    \includegraphics[width=\textwidth]{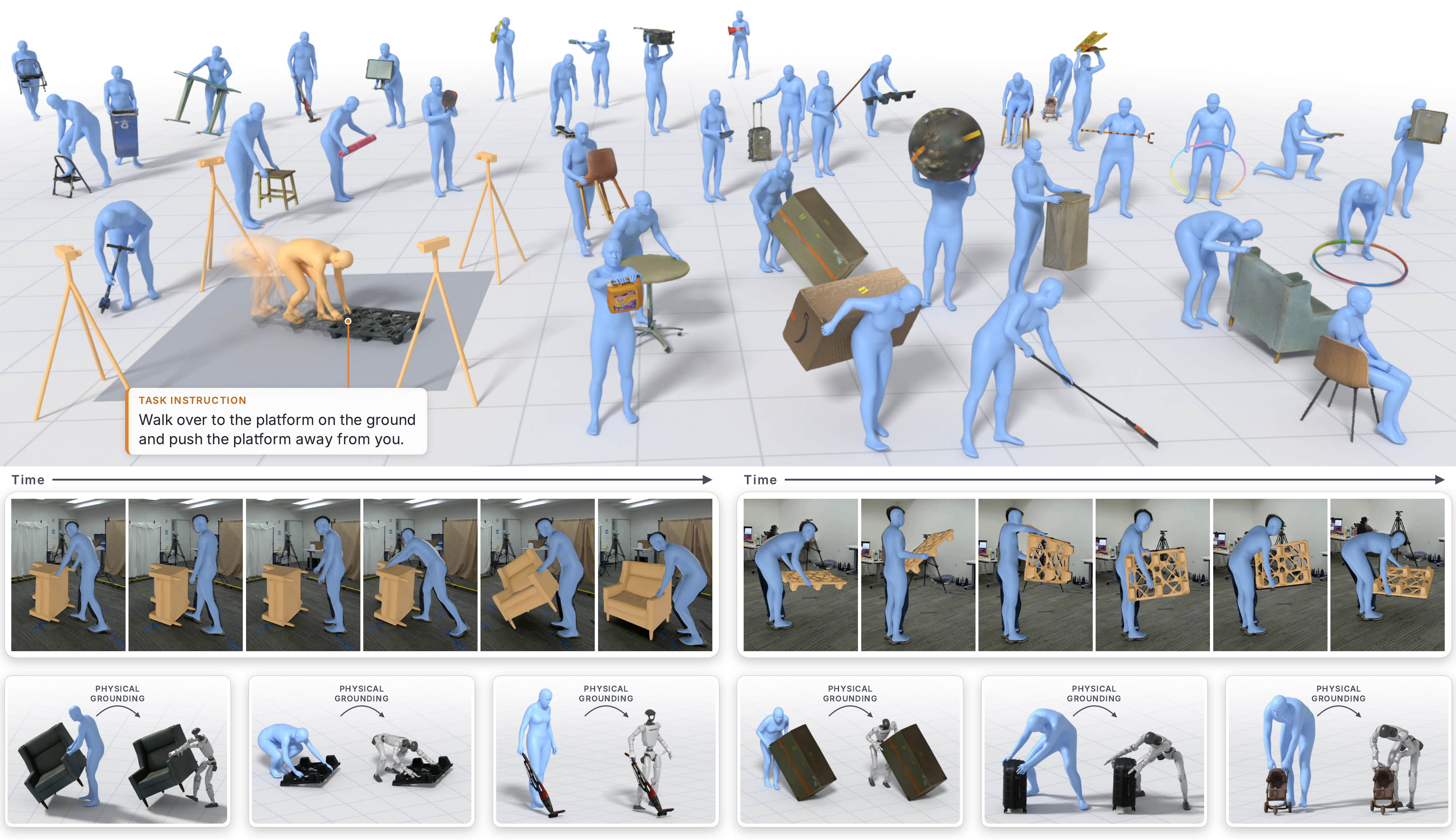}
    \vspace{-21pt}
    \captionof{figure}{\textbf{Top:} human-object interactions reconstructed by our markerless annotation pipeline, each from a different episode. The capture setup uses four synchronized stereo cameras, where the highlighted human subject (yellow, with earlier poses faded) performs an episode following its natural-language task description. \textbf{Middle:} two example episodes with the annotated body (blue) and object (orange) meshes overlaid on the real video. \textbf{Bottom:} interactions retargeted and physically grounded to a humanoid robot.}
    \label{fig:teaser}
\end{center}%
\vspace{-0pt}%
}]
\begin{abstract}  
    Learning to reconstruct, forecast, and imitate human-object interactions (HOI) requires 4D data that records how both the person and the object move. Existing 4D HOI datasets, however, remain small, because they rely on markers, wearable sensors, or manual annotation. We introduce FORM-HOI, a large-scale 4D HOI dataset captured without markers or wearable sensors, with 43.6 hours of multiview stereo video of 50 subjects interacting with 96 everyday objects. An automatic pipeline annotates the recordings by fusing per-view predictions of vision foundation models into whole-body motion and metric 6-DoF object trajectories. Automated checks and a lightweight human review then flag failure segments without changing any pose. Against marker-based motion capture, the annotations reach centimeter-level accuracy. We further retarget the interactions onto a humanoid robot and learn loco-manipulation policies in physics simulation, yielding successful policy trajectories for every object. Training with FORM-HOI improves the cross-domain generalization of 4D HOI reconstruction and motion forecasting methods. It also makes humanoid policy learning substantially more reliable. Project page: \url{https://nvidia-isaac.github.io/FORM-HOI/}
\end{abstract}

\vspace{-10pt}
\section{Introduction}

Capturing whole-body human-object interactions (HOI) in 4D, \ie, the 3D motion of both the person and the object over time, provides the training data for methods that reconstruct interactions from video~\cite{xie2023vistracker,xie2026cari4d}, forecast their motion~\cite{xu2023interdiff,soraki2026objectforesight}, and teach humanoid robots to manipulate objects~\cite{yang2025omniretarget,weng2025hdmi}. Yet, captured 4D HOI datasets remain far smaller than the data behind vision foundation models that segment~\cite{ravi2024sam2}, estimate depth~\cite{wen2025stereo}, and recover object poses~\cite{foundationposewen2024} and human bodies~\cite{yang2026sam3dbody} in unseen scenes. What prevents 4D HOI data from reaching a similar scale?

Existing datasets obtain human and object poses in three ways (Table~\ref{tab:hoi-datasets}). Marker-based systems~\cite{krebs2021kitbimanual,jiang2023chairs,liu2025core4d,cao2026acedata} track optical markers attached to the body and to each object, while inertial systems~\cite{zhang2022couch,zhang2024hoim3,guzov2024ireplica} read sensors worn by the subject or mounted on the object. Both require instrumenting every subject and object before recording. Visual fitting~\cite{xu2021d3dhoi,bhatnagar2022behave,huang2022intercap,kogashi2026mmhoi} instead fits body and object models to RGB or RGB-D images, and dense studios with 32 to 76 cameras~\cite{zhao2024imhoi,zhang2024hoim3,zhang2023neuraldome} reduce occlusion. Despite their differences, however, all of these pipelines either instrument every subject and object or rely on manual labeling, initialization, or correction at some step, an effort that grows with every recorded subject, object, and hour.

\begin{table*}[t]
\centering
\fontsize{7.5}{9}\selectfont
\setlength{\tabcolsep}{1.0pt}
\renewcommand{\arraystretch}{1.12}
\begin{NiceTabular*}{\textwidth}{@{\extracolsep{\fill}}lrrrrrcccccccccc@{}}
\CodeBefore
\rowcolors{3}{black!5}{}
\rowcolor{formhoirow}{17} %
\Body
\toprule
\multirow{2}{*}{Dataset} & \multicolumn{4}{c}{Collection Size} & \multicolumn{3}{c}{Observations} & \multicolumn{5}{c}{Annotation Pipeline} & \multicolumn{2}{c}{Robotic} & \\
\cmidrule(lr){2-5}\cmidrule(lr){6-8}\cmidrule(lr){9-13}\cmidrule(lr){14-15}
 & Subjects & \makecell{Object\\Instances} & \makecell{Object\\Categories} & Hours & \makecell{Exocentric\\Views} & Depth & \makecell{Stereo\\Image} & \makecell{Object\\Mesh} & \makecell{Object\\Texture} & \makecell{Body\\Pose} & \makecell{Object\\Pose} & \makecell{Automatic\\Annotation} & Retargeting & Grounding & \makecell{Commercial\\Use} \\
\midrule
KIT Bimanual~\cite{krebs2021kitbimanual} & 2 & 21 & 17 & 1.2 & 3 & $\greencheckmark$ & $\redxmark$ & $\greencheckmark$ & \orangehalfcircle & M & M & $\greencheckmark$ & $\redxmark$ & $\redxmark$ & $\redxmark$ \\
D3D-HOI~\cite{xu2021d3dhoi} & 5 & 24 & 8 & 0.4 & 1 & $\redxmark$ & $\redxmark$ & $\greencheckmark$ & $\redxmark$ & V & V & $\redxmark$ & $\redxmark$ & $\redxmark$ & $\redxmark$ \\
BEHAVE~\cite{bhatnagar2022behave} & 8 & 20 & 14 & 4.6 & 4 & $\greencheckmark$ & $\redxmark$ & $\greencheckmark$ & $\greencheckmark$ & V & V & $\redxmark$ & $\redxmark$ & $\redxmark$ & $\redxmark$ \\
InterCap~\cite{huang2022intercap,huang2024intercap} & 10 & 10 & 8 & 0.6 & 6 & $\greencheckmark$ & $\redxmark$ & $\greencheckmark$ & $\redxmark$ & V & V & $\redxmark$ & $\redxmark$ & $\redxmark$ & $\redxmark$ \\
COUCH~\cite{zhang2022couch} & 6 & 4 & 2 & 3.5 & 4 & $\greencheckmark$ & $\redxmark$ & $\greencheckmark$ & $\greencheckmark$ & I+V & V & $\redxmark$ & $\redxmark$ & $\redxmark$ & $\redxmark$ \\
HODome~\cite{zhang2023neuraldome} & 10 & 23 & 19 & 4.6 & \textbf{76} & $\redxmark$ & $\redxmark$ & $\greencheckmark$ & $\greencheckmark$ & V & M+V & $\redxmark$ & $\redxmark$ & $\redxmark$ & $\redxmark$ \\
CHAIRS~\cite{jiang2023chairs} & 46 & 81 & 4 & 17.3 & 4 & $\redxmark$ & $\redxmark$ & $\greencheckmark$ & $\redxmark$ & M+I & M+I & $\greencheckmark$ & $\redxmark$ & $\redxmark$ & $\redxmark$ \\
HOI-M$^{3}$~\cite{zhang2024hoim3} & 31 & 90 & 67 & 20.6 & 42 & $\redxmark$ & $\redxmark$ & $\greencheckmark$ & \orangehalfcircle & V & I+V & $\redxmark$ & $\redxmark$ & $\redxmark$ & $\redxmark$ \\
IMHD$^{2}$~\cite{zhao2024imhoi} & 9 & 9 & 9 & 1.1 & 32 & $\redxmark$ & $\redxmark$ & $\greencheckmark$ & $\greencheckmark$ & V & V & $\redxmark$ & $\redxmark$ & $\redxmark$ & $\redxmark$ \\
H-contact~\cite{guzov2024ireplica} & 8 & 12 & 8 & 3.0 & 2 & $\redxmark$ & $\redxmark$ & $\redxmark$ & $\redxmark$ & I & $\redxmark$ & $\redxmark$ & $\redxmark$ & $\redxmark$ & $\redxmark$ \\
CORE4D~\cite{liu2025core4d} & 31 & 37 & 6 & 3.1 & 4 & $\redxmark$ & $\redxmark$ & $\greencheckmark$ & $\redxmark$ & M+I & M & $\redxmark$ & \orangehalfcircle & \orangehalfcircle & $\greencheckmark$ \\
MMHOI~\cite{kogashi2026mmhoi} & 13 & 22 & 22 & 2.2 & 4 & $\greencheckmark$ & $\redxmark$ & $\greencheckmark$ & $\redxmark$ & V & V & $\redxmark$ & $\redxmark$ & $\redxmark$ & $\greencheckmark$ \\
Contact4D~\cite{song2026contact4d} & 7 & 6 & 6 & 1.7 & 18 & $\redxmark$ & $\redxmark$ & $\redxmark$ & $\redxmark$ & V & $\redxmark$ & $\redxmark$ & $\redxmark$ & $\redxmark$ & $\greencheckmark$ \\
ACE-Data-0~\cite{cao2026acedata} & 15 & 25 & 16 & 38.2 & 8 & $\redxmark$ & $\redxmark$ & $\greencheckmark$ & $\redxmark$ & M & M & $\greencheckmark$ & $\redxmark$ & $\redxmark$ & $\redxmark$ \\
FORM-HOI (Ours) & \textbf{50} & \textbf{96} & \textbf{77} & \textbf{43.6} & 4 & \greencheckmark & \greencheckmark & \greencheckmark & \greencheckmark & V & V & \greencheckmark & \greencheckmark & \greencheckmark & \greencheckmark \\
\bottomrule
\end{NiceTabular*}
\vspace{-10pt}
\caption{\textbf{Comparison of full-body human-object interaction datasets with exocentric visual observations.} Pose sources: M = attached optical/fiducial markers; I = inertial sensing; V = visual fitting, possibly with manual annotation or correction. Object Texture indicates that the released object meshes carry color information. Automatic Annotation indicates both human and object motion are produced without manual labeling, initialization, correction, or alignment. Human review that only flags failures does not count. Datasets without Automatic Annotation typically need manual work at steps such as object pose fitting~\cite{bhatnagar2022behave,zhang2022couch,huang2022intercap,huang2024intercap,xu2021d3dhoi,kogashi2026mmhoi,liu2025core4d}, segmentation~\cite{bhatnagar2022behave,zhang2022couch,zhang2024hoim3,zhao2024imhoi}, or sensor stream alignment~\cite{zhang2023neuraldome,zhang2024hoim3,zhao2024imhoi,kogashi2026mmhoi}, or release no object motion~\cite{guzov2024ireplica,song2026contact4d}. Robotic Retargeting indicates mapping the captured motion onto a robot. Robotic Grounding denotes feasibility of task execution with physics simulation for every object. \orangehalfcircle{} marks partial coverage such as the single task demonstrated in \cite{liu2025core4d}. Where a public release was verified, statistics are counted from it and may differ from the original papers~\cite{xu2021d3dhoi,bhatnagar2022behave,zhao2024imhoi,cao2026acedata}. 
Among them, FORM-HOI is the largest in scale, and features a broad range of favorable properties.}
\label{tab:hoi-datasets}
\vspace{-10pt}
\end{table*}

Such requirements have, to date, limited the scale of 4D HOI data. In practice, learning-based methods are still commonly trained on BEHAVE~\cite{bhatnagar2022behave}, a rather small dataset with 8 subjects and 20 objects recorded over 4.6 hours. For example, the released models of VisTracker~\cite{xie2023vistracker} and InterDiff~\cite{xu2023interdiff} are trained on BEHAVE, and CARI4D~\cite{xie2026cari4d} trains its contact reasoning on BEHAVE and HODome~\cite{zhang2023neuraldome}. Beyond scale, existing 4D HOI datasets have largely overlooked robot learning, which faces the same data shortage. Recent humanoid controllers learn whole-body manipulation from retargeted human-object demonstrations~\cite{yang2025omniretarget,weng2025hdmi,zhao2025resmimic,cao2026weave}, yet among the prior datasets in Table~\ref{tab:hoi-datasets}, only CORE4D~\cite{liu2025core4d} transfers its interactions to a robot, and only for one object category. Such transfer also demands high annotation quality. A kinematic retarget reproduces poses but not the contacts and forces that move the object, so the retargeted motion must also be made physically executable with the object, a step that annotation artifacts such as inaccurate contacts make difficult~\cite{xu2025intermimic}.

To address these limitations, we present FORM-HOI, a large-scale 4D dataset of whole-body human-object interactions captured without markers or wearable sensors (Fig.~\ref{fig:teaser}). It contains 43.6 hours of synchronized stereo video from four views, in which 50 subjects interact with 96 everyday objects from 77 categories, each episode following a short natural-language instruction. To annotate these recordings from images alone, we develop an automatic annotation pipeline that fuses per-view predictions of vision foundation models into whole-body motion and metric 6-DoF object trajectories (Fig.~\ref{fig:pipeline}). It builds on FoundationStereo~\cite{wen2025stereo} for depth, SAM3D-Body~\cite{yang2026sam3dbody} for the human body, and FoundationPose~\cite{foundationposewen2024} for the object. Automated checks and a lightweight human review then flag failure segments without changing any pose. Against marker-based motion capture, the annotations reach centimeter-level accuracy (Sec.~\ref{sec:the_dataset}). Finally, to close the gap to robot learning, we retarget the interactions onto a Unitree G1 humanoid robot and learn loco-manipulation policies in physics simulation. Our contributions can be summarized as follows:
\begin{myitem}
    \item We present FORM-HOI, a large-scale markerless 4D HOI dataset. Among the datasets in Table~\ref{tab:hoi-datasets}, it has the most subjects, object instances, object categories, and hours, and it is the only one with stereo images. 
    \item We develop an automatic annotation pipeline that recovers MHR~\cite{MHR:2025} body motion and metric 6-DoF object trajectories by fusing predictions of vision foundation models.
    \item We retarget the interactions onto a Unitree G1 humanoid and learn loco-manipulation policies in physics simulation, yielding robot-object trajectories for humanoid learning.
    \item We show that training with FORM-HOI improves multiple downstream tasks including 4D HOI reconstruction, motion forecasting, and robotic learning.
\end{myitem}

\section{Related Work}\label{sec:related}

\boldparagraphstart{Human-Object Interaction Dataset.}
Human-body and object interaction datasets pair registered human and object geometry with multiview RGB-D~\cite{bhatnagar2022behave,huang2022intercap} or dense multiview RGB~\cite{zhang2023neuraldome,zhao2024imhoi}, or cover articulated furniture~\cite{jiang2023chairs}, multiple objects~\cite{lv2024himo,zhang2024hoim3,lu2025humoto}, collaborative~\cite{liu2025core4d} and egocentric~\cite{xu2025intervla} human-object-human activities, reconstructed~\cite{pan2023adt,kim2025parahome} or virtual scenes~\cite{jiang2024trumans,jiang2024lingo}, object physical properties~\cite{wang2025pahoi}, and multimodal sensing~\cite{cao2026acedata}. Complementary resources expand existing captures through procedural object variation~\cite{xie2024hdm,xie2025intertrack}, simulated trajectories~\cite{li2026policyasdata}, dataset consolidation~\cite{xu2025interact}, and semantic annotation~\cite{yang2024fhoi}. We compare representative datasets with exocentric visual observations in Table~\ref{tab:hoi-datasets}. It omits motion-only datasets such as GRAB~\cite{taheri2020grab}, OMOMO~\cite{li2023omomo}, and \mbox{HUMOTO}~\cite{lu2025humoto}, which release human and object motion but no recorded images or video, since our goal is to close the gap from visual observation to 4D HOI understanding and robotic learning. In comparison, our FORM-HOI records markerless interactions, annotates them automatically followed by automated checks and lightweight human review, and physically grounds them on simulated humanoid robots.

\boldparagraphstart{Hand-Object Interaction Dataset.}
Hand-object datasets annotate hand and object poses~\cite{garciahernando2018fpha,hampali2020honnotate,chao2021dexycb} and add contact maps~\cite{brahmbhatt2020contactpose}, interaction intent~\cite{yang2022oakink}, grasp taxonomy and dynamics~\cite{cho2024hograspnet}, two hands~\cite{kwon2021h2o,hampali2022keypoint}, tools~\cite{liu2024taco}, multi-step tasks~\cite{zhan2024oakink2}, handovers~\cite{wiederhold2023hoh}, articulated objects~\cite{liu2022hoi4d,fan2023arctic}, scanned geometry under fixed grasps~\cite{swamy2023showme}, wearable or multiview capture~\cite{banerjee2025hot3d,wang2025hocap,fu2025gigahands}, indoor and outdoor scenes~\cite{rim2026show3d}, and paired human and robot grasps~\cite{lim2026hrdexdb}. Unlike these hand-centric datasets, FORM-HOI captures whole-body interactions such as dragging chairs, sitting on stools, and lifting large boxes.

\boldparagraphstart{Human-Object Interaction Annotation Pipeline.}
Full-body pipelines fit human and object models to RGB-D observations~\cite{bhatnagar2022behave}, optionally with manually annotated contacts~\cite{huang2022intercap}, optimize object poses against multiview silhouettes~\cite{zhao2024imhoi}, or add object markers~\cite{zhang2023neuraldome}, object-mounted inertial sensors~\cite{zhang2024hoim3}, or inertial human capture and artist refinement~\cite{lu2025humoto}. Other full-body efforts annotate images~\cite{wen2025open3dhoi,cseke2025pico, xie2022chore} and monocular videos~\cite{wen2025open4dhoi} with reconstruction assistance or human-verified contacts. Hand-object pipelines optimize object poses against multiview silhouettes~\cite{fu2025gigahands}, fit articulated Gaussian surfels to contacts~\cite{cong2026dytact}, combine hand triangulation with multiview object tracking~\cite{rim2026show3d}, or refine template-free tracking with physically constrained Gaussians~\cite{peng2026hostpg}. Others build hand-object video data engines for robot learning~\cite{wang2026egoinfinity,qian2026robotok}. Our markerless pipeline automatically recovers full-body motion and rigid object trajectories from four calibrated stereo pairs and separately acquired object meshes, followed by automatic checks and human review.

\section{Dataset Capture}

We capture interactions with everyday objects that an average person can move and that suit single- or dual-arm interaction. Each episode is guided by a short natural language description of a few sentences directing how a person interacts with one object, and a subject performs actions based on their interpretation of the description. The actions are recorded from four synchronized stereo RGB cameras that are placed at the four corners of the square scene area. The supplementary material illustrates the camera setup, calibration, and a recorded episode.

\boldparagraphstart{Camera Setup.}\label{sec:camera-setup} We use the NVIDIA Nova Orin sensor framework to record from four Leopard Imaging Hawk stereo cameras, each outputting two RGB streams at $1920\times1200$ resolution. The framework synchronizes all cameras, so that their corresponding frames are captured within 100 microseconds of each other. Each camera has a reported horizontal and vertical FOV of $121.5^\circ$ and $73.5^\circ$. We undistort and rectify the raw images with the factory intrinsics and crop them to $1536\times1152$. Each camera stands on a tripod about 140 cm high at a corner of a square area 3 to 4 meters on each side, facing the center and tilted so that an average person is at the center of the frame.

\boldparagraphstart{Calibration.} Calibration expresses all eight cameras, the left and right lens of each stereo camera, in a single metric world frame anchored at the front stereo camera's left lens, so that keypoints, masks, and stereo depth from every view can be combined during annotation. We keep the factory intrinsics and estimate only the camera poses. A participant carries a rigid chessboard through the capture area, turning in place at the center and then walking a circle around it while raising and lowering the board. Board poses seen by neighboring cameras initialize the camera poses, and bundle adjustment then jointly refines all camera and board poses to sub-pixel mean reprojection error. Details are in appendix.

\section{Annotation Pipeline}
\label{sec:annotation}

\begin{figure*}[t]
    \centering
    \includegraphics[width=\textwidth]{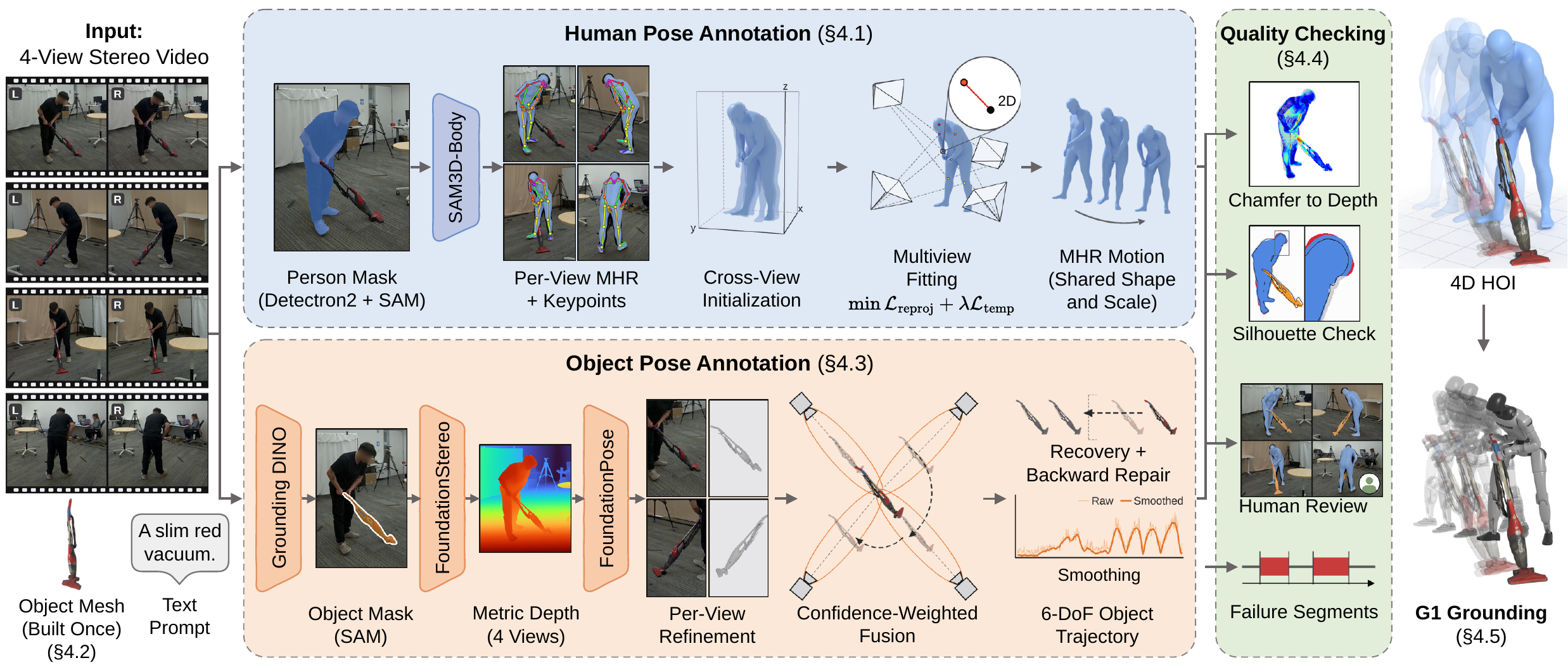}
    \vspace{-20pt}
    \caption{\textbf{Per-clip annotation pipeline.} Given four synchronized stereo videos, a metric object mesh, and a text prompt naming the object, we annotate the person and the object separately. Detectron2~\cite{wu2019detectron2} and SAM~\cite{ravi2024sam2,carion2025sam3} segment the person, and SAM3D-Body~\cite{yang2026sam3dbody} predicts per-view MHR~\cite{MHR:2025} parameters and 2D keypoints, which are averaged in the world frame and refined by multiview fitting. Grounding DINO~\cite{liu2023grounding} and SAM segment the object, FoundationStereo~\cite{wen2025stereo} provides metric depth, and per-view FoundationPose~\cite{foundationposewen2024} trackers are refined independently and fused at every frame. The fused pose restarts all trackers at the next frame. Automated checks and a subsequent lightweight human review mark failure segments before retargeting and physical grounding on a Unitree G1 humanoid.}
    \label{fig:pipeline}
    \vspace{-10pt}
\end{figure*}

Our per-clip annotation pipeline (Fig.~\ref{fig:pipeline}) reconstructs human and object poses in 4D (3D over time) from multiview stereo RGB alone, without wearable sensors or markers.

\subsection{Human Pose Annotation}\label{sec:human-pose}
We reconstruct temporally coherent human motion in three steps described below. Because the four cameras view the subject from complementary directions, body parts occluded in one view by the object or the body itself typically remain visible in another, and the multiview fitting exploits this redundancy to reduce errors under occlusion.

\boldparagraphstart{Per-View Estimation.} Detectron2~\cite{wu2019detectron2} detections are associated into smoothed tracks, and the primary person is selected using motion, bounding-box size, and image position. The highest-confidence detection in the selected track prompts SAM~\cite{ravi2024sam2,carion2025sam3} to generate temporally consistent human masks. For each frame and view, SAM3D-Body~\cite{yang2026sam3dbody} takes the RGB image, human mask, and camera intrinsics as input and predicts monocular MHR~\cite{MHR:2025} parameters and 70 projected 2D keypoints, which provide fixed observations for multiview fitting. Because these keypoints are defined on the MHR body, each matches a keypoint of the fitted model directly. 

\boldparagraphstart{Cross-View Initialization.} We transform the monocular predictions into the world frame and average their parameters across views. Rotations use a sign-invariant quaternion mean for 3-DoF joints and circular averaging for 1-DoF joints, avoiding angular wraparound. Other parameters are averaged arithmetically. If the views disagree, their average can match none of them. We detect such frames by comparing the 3D keypoints of the averaged body with those predicted from each view. In these frames, we instead take the pose predicted from the view that agrees best with the other views. To prevent jumps, this view changes only after another view agrees clearly better for ten consecutive frames.

\boldparagraphstart{Multiview Fitting.} Starting from this initialization, we refine the whole sequence so that the keypoints of the fitted body, projected into each camera, coincide with the 2D keypoints that SAM3D-Body~\cite{yang2026sam3dbody} predicts in that view. We jointly optimize per-frame translation \(\mathbf p_t\), root rotation \(\mathbf r_t\), body pose \(\mathbf b_t\), and hand pose \(\mathbf h_t\), collected as \(\mathbf z_t = [\mathbf p_t^{\mathsf T},\mathbf r_t^{\mathsf T},\mathbf b_t^{\mathsf T},\mathbf h_t^{\mathsf T}]^{\mathsf T}\).
Rotations are optimized in continuous representations: 6D coordinates~\cite{zhou2019continuity} for 3-DoF rotations (\eg, hips and shoulders) and sine-cosine pairs for 1-DoF angles (\eg, knee and elbow bending). Shape \(\boldsymbol\beta\) and scale \(\mathbf s\) are shared across the sequence. For a sequence of \(T\) frames, let \(\Theta=(\{\mathbf z_t\}_{t=1}^{T},\boldsymbol\beta,\mathbf s)\) denote all optimization variables, \(\mathbf X_{tk}(\Theta)\) the world-space position of MHR~\cite{MHR:2025} keypoint \(k\in\{1,\dots,70\}\) at frame \(t\), and \(\widehat{\mathbf u}_{ctk}\) the corresponding SAM3D-Body 2D keypoint in camera \(c\in\{1,\dots,4\}\). Let \(\mathbf e_{ctk}=\pi_c(\mathbf X_{tk}(\Theta))-\widehat{\mathbf u}_{ctk}\) be the residual under the fixed calibrated perspective projection \(\pi_c\). We minimize robust reprojection error across views:
\begin{equation}\label{eq:reproj}
  \mathcal L_{\mathrm{reproj}}
  = \frac{1}{B}\sum_{b=1}^{B}
  \frac{
    \sum_{t\in\mathcal T_b,c,k}
    \alpha_k w_{ctk}
    \rho_{\sigma}(\mathbf e_{ctk})
  }{
    \sum_{t\in\mathcal T_b,c,k}w_{ctk}
  }.
\end{equation}
Here, \(\rho_{\sigma}\) is the robust Geman-McClure penalty~\cite{geman1987statistical} with scale \(\sigma\), which limits the influence of erroneous predictions. The weights \(w_{ctk}\) lower the influence of keypoints that are likely occluded, so each body part is determined mainly by the views that observe it. A keypoint counts as likely occluded in a view when that view's SAM3D-Body mesh places it behind another body part or when it falls outside the human mask. Anatomical weights \(\alpha_k\) give equal aggregate importance to facial landmarks, major body joints, feet, hands, and auxiliary landmarks. For memory efficiency, the loss is evaluated in \(B\) 64-frame chunks \(\mathcal T_b\), normalized within each chunk, and averaged over the chunks, so every optimization step still uses the full sequence.

To keep the motion smooth, temporal regularization penalizes changes of \(\mathbf z_t\) between consecutive frames, \({\mathcal L_{\mathrm{temp}}=\frac{1}{T-1}\sum_{t=2}^{T}\lVert\mathbf z_t-\mathbf z_{t-1}\rVert_2^2}\).
The complete fitting objective is \(\min_{\Theta}\mathcal L_{\mathrm{reproj}}+\lambda_{\mathrm{temp}}\mathcal L_{\mathrm{temp}}\) with \(\lambda_{\mathrm{temp}}=2\).

The supplementary material details the initialization, the weights, the robust loss, and the optimizer. Finally, we convert the fitted MHR~\cite{MHR:2025} motion to SMPL~\cite{loper2015smpl} and SOMA~\cite{saito2026soma}, so that FORM-HOI can be used with methods built on any of these body models.

\subsection{Object 3D Asset Reconstruction}
\label{sec:object-asset}

We acquire each object mesh at metric scale once and reuse it across recordings of the same object. We first try a handheld 3D scanner (Einstar) on every object, which captures the object's surface from multiple viewpoints and produces a metric mesh. The object is repositioned as needed to expose otherwise hidden surfaces. Handheld scanners, however, often fail on highly reflective surfaces, on dark materials that absorb the projected light, and on large plain or symmetric surfaces where they lose tracking.

When a scan fails, we instead reconstruct the object from a dedicated stereo recording with BundleSDF~\cite{wen2023bundlesdf}. We record two camera passes around the object, repositioning it between passes to expose previously hidden surfaces. Camera poses from CuSfM~\cite{yu2025cusfm}, SAM~\cite{ravi2024sam2,carion2025sam3} object masks, and FoundationStereo~\cite{wen2025stereo} metric depth support an initial signed-distance-field reconstruction from the first pass. FoundationPose~\cite{foundationposewen2024} tracks this initial mesh to align observations across object orientations, after which BundleSDF reconstructs a textured mesh from the merged observations. Metric scale is supplied by the calibrated stereo depth. Inspired by GATOR~\cite{wu2026gator}, we further refine each object mesh with a \mbox{GPT-6}~\cite{openai2026gpt6astra} agent that repairs its geometry and assigns physical parameters so as to be simulation-ready for robotic grounding (Sec.~\ref{sec:retargeting}), \eg, a chair placed upright should stand stably under gravity.

\subsection{Object Pose Annotation}\label{sec:object-pose}

We recover the object's metric 6-DoF trajectory by tracking it jointly in all four views, so that well-observed views reduce errors when the body occludes the object in others.

\boldparagraphstart{Per-View Refinement.} Given the object mesh from Sec.~\ref{sec:object-asset}, we run four FoundationPose~\cite{foundationposewen2024} trackers, one for each left-camera stereo stream. Initial registration uses RGB, depth, and object masks to generate, refine, and rank pose hypotheses. At each later frame, let \(\mathbf E_c\) denote the camera-to-world transform and \(\overline{\mathbf T}_{t-1}\) the previous fused object-to-world pose. Each tracker independently refines the same world-pose initialization, expressed in its own camera coordinates, \(\widehat{\mathbf T}_{ct}=\mathbf E_c\,\mathcal F_{ct}(\mathbf E_c^{-1}\overline{\mathbf T}_{t-1})\),
where \(\mathcal F_{ct}\) denotes two FoundationPose refinement iterations on the current RGB-D observation. The refined poses are then fused into a single pose \(\overline{\mathbf T}_t\), as described next, which initializes all four trackers at the next frame.

\boldparagraphstart{Confidence-Weighted Fusion.} To fuse the refined poses, we first decide which of the views to use and how much to trust each, since a tracker can drift when its camera sees little of the object. Each of the four refined poses \(\widehat{\mathbf T}_{ct}\) is a candidate for the fused pose, and we score every candidate in all four cameras. In each camera, the object rendered at the candidate pose with a depth buffer is compared with the observed object mask by intersection over union (IoU), ignoring pixels covered by the human mask so that occlusion by the person is not counted as error. The candidate's view score \(\nu_{ct}\) averages this IoU over the cameras in which enough of the object is visible outside the human mask. Scoring a candidate in the other cameras also exposes its error along its own camera's optical axis, which appears there as a sideways shift. We set the selection threshold to \(\tau_{\mathrm{sel}}=0\) and fuse candidates above it with confidence \(w_{ct}=\nu_{ct}^{p}\), whose maximum is 1. The exponent \(p\), given in the appendix, controls how strongly well-aligned candidates dominate. For each selected candidate, translation precision is anisotropic, \(\mathbf P_{ct}=w_{ct}\mathbf R_c\operatorname{diag}(1,1,0.5)\mathbf R_c^{\mathsf T}\),
where \(w_{ct}\) is its confidence and \(\mathbf R_c\) is the rotation of \(\mathbf E_c\). This reduces the influence of translation errors along each camera's optical axis. Writing each candidate as \((\widehat{\mathbf R}_{ct},\widehat{\mathbf p}_{ct})\) and the set of selected candidates as \(\mathcal S_t\), fusion yields
\begin{align}
  \overline{\mathbf p}_t
  &= \bigl(\textstyle\sum_{c\in\mathcal S_t}\mathbf P_{ct}\bigr)^{-1}
     \textstyle\sum_{c\in\mathcal S_t}\mathbf P_{ct}\widehat{\mathbf p}_{ct},\\
  \overline{\mathbf R}_t
  &= \operatorname{arg\,min}_{\mathbf R\in SO(3)}
     \textstyle\sum_{c\in\mathcal S_t}w_{ct}
     \lVert\mathbf R-\widehat{\mathbf R}_{ct}\rVert_F^2.
\end{align}

\boldparagraphstart{Recovery and Smoothing.} When no candidate scores above \(\tau_{\mathrm{sel}}\), we rerun the object pose initialization from its masks and depth using FoundationPose~\cite{foundationposewen2024}. If this fails, we keep the previous pose and mark the frame invalid in the released per-frame pose-validity mask. After the forward pass, recovery events and abrupt rotation changes trigger backward tracking from a later stable pose, whose estimates replace the forward ones only if they pass validity, view-score, and continuity checks. Because each frame is refined and fused from its own observations, the trajectory may also keep small jitter that a rigid object does not have. To reduce such jitter, which harms learning forecasting models or robot policies, we smooth each valid segment with an adaptive One Euro filter~\cite{casiez2012one}, run forward and then backward so that it does not lag, with a cutoff that rises with the object's speed to keep fast motion. More details are in appendix.

\begin{figure*}[t]
  \centering
  \includegraphics[width=\textwidth]{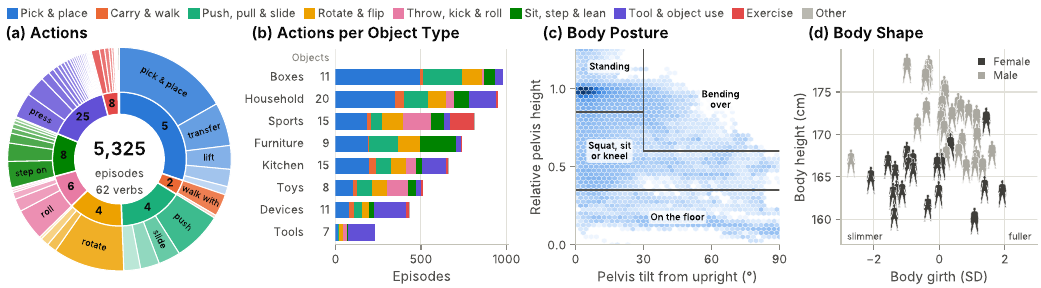}
  \vspace{-20pt}
  \caption{\textbf{Diversity of actions, objects, postures, and body shapes.} \textbf{(a)} 5,325 episodes by verb family (inner ring, with its verb count) and by verb (outer ring, 62 verbs). \textbf{(b)} Episodes per object type, stacked by verb family, with each type's number of objects. \textbf{(c)} Human pelvis height, as a fraction of its standing value, versus pelvis tilt from vertical. \textbf{(d)} Fitted MHR~\cite{MHR:2025} bodies of the 50 subjects, placed by body height and body girth (the first principal component of the height-normalized meshes in standard deviations).}
  \label{fig:diversity}
  \vspace{-10pt}
\end{figure*}

\subsection{Quality Checking}\label{sec:quality_check}

We assess the reconstructions with automated geometric checks, followed by a lightweight human review. The automated checks compare the human and object meshes with the observed stereo depth and segmentation masks in every view. Persistent deviations are recorded as temporal failure segments. Because the checks rely on estimated depth and segmentation, human reviewers then inspect multiview videos with the meshes overlaid and mark intervals with pose or tracking errors, without changing any pose. Sequences with a large fraction of invalid frames are rejected. The remaining sequences are released with the failure segments from both the automated checks and the human review, so that users can opt to exclude unreliable frames. Details are in the appendix.

\subsection{Robotic Retargeting and Physical Grounding}\label{sec:retargeting}
FORM-HOI does not stop at human-object annotations, but further bridges the gap to physically grounded robotic learning. As the last stage of the annotation pipeline, we transfer each interaction from the person to a Unitree G1 humanoid with dexterous hands, then train a loco-manipulation policy with the same object in physics simulation. The result is a physically grounded robot-object counterpart of the human demonstration for every object.

\boldparagraphstart{Kinematic Retargeting.} We retarget the SOMA~\cite{saito2026soma} body motion to the G1 with the retargeter of CHORD~\cite{zhu2026learning}. Because neither the motion nor the object is rescaled, inverse kinematics places the robot's hands where the person held the object and its feet where the person's feet were planted, which preserves the footsteps and object interactions of loco-manipulation.

\boldparagraphstart{Contact Annotation.} A kinematic retarget specifies where the robot's hands go, but not when they should hold the object. We therefore label contact automatically for each hand and frame. A hand is in contact when its palm lies within 2\,cm of an object mesh vertex at the annotated pose. Inverse kinematics places the robot palm at the person's wrist. Because FORM-HOI places the body and the object accurately in one metric frame, these labels need no manual annotation. They tell policy learning when to grasp, hold, and release. CHORD~\cite{zhu2026learning} computes its force-closure reward, which measures how well the simulated hand contacts resist external wrenches, only for hands labeled in contact. The labels thus decide when a firm grip is rewarded, while the policy still finds its own grasp.

\boldparagraphstart{Physical Grounding.} A kinematic retarget reproduces robot poses but not forces. Robot fingers can sink into the object, and feet can slide. We therefore train on the retargets in physics simulation with CHORD~\cite{zhu2026learning}, whose policy learns to follow the retargeted motion and the demonstrated object trajectory while discovering its own grasps under simulated contact and gravity. Across the full corpus, we obtain successful policy rollout trajectories on every object in FORM-HOI. These kinematic retargets with the successful simulated rollouts, per-hand contact labels, and simulation-ready object models will be released, so that FORM-HOI can directly serve as training data for humanoid robots. Details are in the appendix.

\section{The FORM-HOI Dataset}\label{sec:the_dataset}

\boldparagraphstart{Dataset Statistics.} FORM-HOI is a large-scale dataset of human-object interactions. It captures 5,325 episodes totaling 43.6 hours of interaction data, where each episode is one interaction recorded by all four stereo cameras. There are 50 human subjects, consisting of 20 females and 30 males. Each episode comes with multiview stereo RGB streams, estimated depth, segmented human and object masks, and ground-truth annotations of rigid object poses and human poses in MHR~\cite{MHR:2025}, SMPL~\cite{loper2015smpl}, and SOMA~\cite{saito2026soma}.

\boldparagraphstart{Diversity.} Fig.~\ref{fig:diversity} plots the dataset's diversity, and the appendix visualizes the human subjects and objects in detail.

\boldparagraphstart{Annotation Quality.} We evaluate the FORM-HOI annotation pipeline on a separate 16 sequences involving eight objects (two sequences each), where an 18-camera Vicon motion capture system records simultaneously with our capture setup (Sec.~\ref{sec:camera-setup}). The human ground-truth reference is an MHR~\cite{MHR:2025} body fitted to the Vicon markers. The object references are Vicon rigid-body poses. We report the human and object surface chamfer distance (CD) to these references and the distances to the Vicon markers. \mbox{Table}~\ref{tab:vicon-mean-std} shows the results. Example qualitative results are shown in Fig.~\ref{fig:teaser} and appendix.

\begin{table}[t]
\centering
\fontsize{7.5}{9}\selectfont
\setlength{\tabcolsep}{3pt}
\renewcommand{\arraystretch}{1.12}
\newcommand{\vicsd}[1]{{\fontsize{6.5}{9}\selectfont\color{gray}$\pm$#1}}
\begin{tabular*}{\linewidth}{@{\extracolsep{\fill}}cccc@{}}
  \toprule
  \multicolumn{2}{c}{Human (cm)$\downarrow$} & \multicolumn{2}{c}{Object (cm)$\downarrow$} \\
  \cmidrule(r){1-2}\cmidrule(l){3-4}
  CD & $E_{\mathrm{marker}}$ & CD & $E_{\mathrm{marker}}$ \\
  \midrule
  0.96~\vicsd{0.11} & 0.97~\vicsd{0.13} & 0.25~\vicsd{0.12} & 0.62~\vicsd{0.35} \\
  \bottomrule
\end{tabular*}
\vspace{-8pt}

\caption{\textbf{Evaluation of our automatic annotation generation pipeline against the Vicon reference.} Mean and standard deviation are computed over all 9,474 frames without filtering by quality checks (Sec.~\ref{sec:quality_check}) to evaluate the automatic annotation generation quality. $E_{\mathrm{marker}}$ denotes distance from each Vicon marker to the annotated human mesh surface, and object marker position error.}
\vspace{-10pt}
\label{tab:vicon-mean-std}
\end{table}

\section{Experiments}

\subsection{Application: Learning 4D HOI Reconstruction}\label{sec:hoi-recon}

Reconstructing 4D human-object interactions from monocular RGB video would make everyday videos a scalable source of interaction data. This application tests whether FORM-HOI improves learned 4D HOI reconstruction. We select two methods that cover complementary settings. CARI4D~\cite{xie2026cari4d} needs no object template. It reconstructs the object mesh from the first frame and refines the human and object motion with a learned contact-reasoning network. VisTracker~\cite{xie2023vistracker} tracks a known object template. It reconstructs the human and the object in each frame with learned neural fields and recovers the object pose in occluded frames from the human motion. Both train on videos with aligned 3D human and object motion, which FORM-HOI provides.

\boldparagraphstart{Experimental Setup.} Both methods are evaluated on the unseen dataset InterCap~\cite{huang2022intercap}, so the comparison measures cross-domain generalization. For CARI4D~\cite{xie2026cari4d}+FORM, we train its refinement network with FORM-HOI making up one third of each batch. Following CARI4D, we report Chamfer distances of the human, object, and combined meshes (CD-h, CD-o, CD-c) and acceleration errors of the human and the object (Acc-h, Acc-o). The predictions are aligned to the ground truth in the first frame, and the same transformation is applied to the whole video as in \cite{xie2026cari4d}.

\begin{table}[t]
\centering
\fontsize{7.5}{9}\selectfont
\setlength{\tabcolsep}{3pt}
\renewcommand{\arraystretch}{1.12}
\begin{NiceTabular}{@{}lrrrw{r}{28.5pt}w{r}{28.5pt}@{}}
\CodeBefore
\rowcolor{formhoirow}{5,8} %
\Body
  \toprule
  \multirow{2}{*}{Variants} & \multicolumn{3}{c}{Chamfer dist.\ (cm)$\downarrow$} & \multicolumn{2}{c}{Accel.\ (cm/frame$^2$)$\downarrow$} \\
  \cmidrule(lr){2-4}\cmidrule(l){5-6}
   & CD-h & CD-o & CD-c & Acc-h & Acc-o \\
  \midrule
  \multicolumn{6}{@{}l}{\textit{Template-free HOI reconstruction}} \\
  CARI4D~\cite{xie2026cari4d}      & 11.06 & 15.69 & 12.88 & 1.25 & 0.82 \\
  CARI4D~\cite{xie2026cari4d}+FORM & \textbf{8.99} & \textbf{12.94} & \textbf{10.64} & \textbf{1.16} & \textbf{0.80} \\
  \midrule
  \multicolumn{6}{@{}l}{\textit{Template-based HOI tracking}} \\
  VisTracker~\cite{xie2023vistracker}      & 8.78 & 22.49 & 14.11 & \textbf{0.97} & 1.23 \\
  VisTracker~\cite{xie2023vistracker}+FORM & \textbf{8.74} & \textbf{21.07} & \textbf{13.88} & \textbf{0.97} & \textbf{1.21} \\
  \bottomrule
\end{NiceTabular}
\vspace{-8pt}
\caption{\textbf{4D HOI reconstruction with and without FORM-HOI on the unseen InterCap~\cite{huang2022intercap} dataset.} CARI4D~\cite{xie2026cari4d} results are taken from its paper, where it is trained on BEHAVE~\cite{bhatnagar2022behave} and HODome~\cite{zhang2023neuraldome}. VisTracker~\cite{xie2023vistracker} is the authors' released checkpoint, trained on BEHAVE. The +FORM variants add our FORM-HOI dataset to the same training data and otherwise strictly follow the original setup and released code. 
}
\label{tab:hoi-recon}
\vspace{-10pt}
\end{table}

Following the original setting, we run both variants of VisTracker~\cite{xie2023vistracker} with its own human estimate, SMPL-T~\cite{xie2023vistracker}, which fits one body shape and temporally smooth poses to the whole video. We evaluate both with the protocol of VisTracker: the predicted human and object meshes are jointly aligned to the ground truth with one Procrustes transformation per 10\,s window.

\boldparagraphstart{Results.} As shown in Table~\ref{tab:hoi-recon}, adding FORM-HOI improves both methods on the unseen InterCap~\cite{huang2022intercap} dataset. It improves every metric of CARI4D~\cite{xie2026cari4d}, and mainly the object for VisTracker~\cite{xie2023vistracker}, whose two variants share the same SMPL-T~\cite{xie2023vistracker} human estimate.

\subsection{Application: Learning Motion Forecasting}

Forecasting how a person and a handled object will move is central to anticipating actions and planning robot assistance. We test whether FORM-HOI improves two representative forecasting methods~\cite{xu2023interdiff,soraki2026objectforesight} with released code. Both predict the future of an interaction from a short history, but they differ in what they observe and predict. InterDiff~\cite{xu2023interdiff} forecasts whole-body HOI. From the 3D poses of a person and an object in 10 observed frames and the object shape, it predicts SMPL-H~\cite{romero2017mano} body poses and object 6-DoF poses for the next 25 frames. ObjectForesight~\cite{soraki2026objectforesight} forecasts the object alone. From one camera's scene point cloud and the object poses of three observed frames, it predicts the object's 6-DoF poses for the next eight frames in that camera's coordinates. FORM-HOI supplies what both need, namely accurate 3D motion of the person and the object, and scene geometry with object poses aligned to each camera.

\boldparagraphstart{Experimental Setup.} Both methods are evaluated on InterCap~\cite{huang2022intercap}, which no model sees during training, so the comparison measures cross-domain generalization. For InterDiff~\cite{xu2023interdiff}+FORM, we retrain its diffusion model with its released code on BEHAVE~\cite{bhatnagar2022behave} and FORM-HOI mixed equally. Both variants are compared with the correction step disabled to solely evaluate the effectiveness of the motion generation. We follow the metrics and best-of-many protocol of InterDiff on 512 fixed windows: SMPL-H~\cite{romero2017mano} joint position error (JPE), object translation error (OTE), object rotation error (ORE), and human-object penetration (PEN, the percentage of object points inside the human mesh), averaged over the forecast horizon and taken as the lowest of ten predictions per window as in \cite{xu2023interdiff}.  ORE measures the symmetry-aware geodesic angle.

\begin{table}[t]
\centering
\fontsize{7.5}{9}\selectfont
\setlength{\tabcolsep}{2.2pt}
\renewcommand{\arraystretch}{1.12}
\begin{NiceTabular}{@{}lrrrr@{}}
\CodeBefore
\rowcolor{formhoirow}{4,8} %
\Body
  \toprule
  \multicolumn{5}{@{}l}{\textit{Whole-body HOI forecasting}} \\
  Variants & JPE (cm)$\downarrow$ & OTE (cm)$\downarrow$ & ORE ($^\circ$)$\downarrow$ & PEN (\%)$\downarrow$ \\
  \midrule
  InterDiff~\cite{xu2023interdiff}      & 16.63 & 14.11 & 17.98 & 2.91 \\
  InterDiff~\cite{xu2023interdiff}+FORM & \textbf{11.86} & \textbf{11.32} & \textbf{13.23} & \textbf{1.04} \\
  \midrule
  \multicolumn{5}{@{}l}{\textit{Object-only forecasting}} \\
  Variants & ADE (cm)$\downarrow$ & FDE (cm)$\downarrow$ & ARE ($^\circ$)$\downarrow$ & FRE ($^\circ$)$\downarrow$ \\
  \midrule
  ObjectForesight~\cite{soraki2026objectforesight} & 8.68 & 12.26 & 5.74 & 9.52 \\
  ObjectForesight~\cite{soraki2026objectforesight}+FORM & \textbf{3.06} & \textbf{5.56} & \textbf{5.38} & \textbf{8.91} \\
  \bottomrule
\end{NiceTabular}
\vspace{-8pt}
\caption{\textbf{Motion forecasting with and without FORM-HOI on the unseen InterCap~\cite{huang2022intercap} dataset.} InterDiff~\cite{xu2023interdiff} and ObjectForesight~\cite{soraki2026objectforesight} are the authors' checkpoints, trained on BEHAVE~\cite{bhatnagar2022behave} and EPIC-KITCHENS~\cite{damen2022rescaling}, respectively. The +FORM variants add our FORM-HOI dataset to the original training data and otherwise strictly follow the original setup and released code.}
\label{tab:forecasting}
\vspace{-10pt}
\end{table}

ObjectForesight~\cite{soraki2026objectforesight}+FORM is trained from scratch by the original pipeline on an equal mix of EPIC-KITCHENS~\cite{damen2022rescaling} and FORM-HOI windows, aligned and filtered as described in the supplementary material. We report ObjectForesight's average and final translation errors (ADE, FDE) and rotation errors (ARE, FRE) over the eight-frame horizon, which spans 0.27\,s at 30\,fps. Rotation errors take the minimum over the object's symmetry group.

\boldparagraphstart{Results.} As shown in Table~\ref{tab:forecasting}, adding FORM-HOI consistently improves all metrics for both methods, which tackle two slightly different motion forecasting tasks. Since InterCap~\cite{huang2022intercap} is an unseen dataset, our FORM-HOI dataset demonstrates cross-domain generalization gains.

\subsection{Application: Humanoid Robot Policy Learning}
\label{subsec:humanoid-policy-learning}
This application uses retargeted human-object demonstrations to train feedback controllers for humanoid loco-manipulation.
The output is a learned policy that performs robot actions from observations and motion references or task commands. 
We evaluate two recent leading humanoid policy learning methods, CHORD~\cite{zhu2026learning} and H2S2R~\cite{lum2025crossing}. Both learn from a demonstrated object trajectory in parallel-environment simulation~\cite{mittal2025isaac}, but they differ in how they use the human demonstration. CHORD supervises policy learning with the demonstrated object trajectory, a retargeted reference, and the contact labels of Sec.~\ref{sec:retargeting}, and CHORD initializes each training environment to a state along the reference. H2S2R is object-centric. It is supervised by the demonstrated object trajectory alone and uses the retargeted reference only to initialize each training environment.

\boldparagraphstart{Experimental Setup.} All configurations run on a Unitree G1 humanoid with Dex3 hands, retain a frozen pretrained SONIC~\cite{luo2025sonic} whole-body controller, and learn a task-specific policy. To validate the effectiveness of joint human-object reasoning with FORM-HOI for policy learning, we train each method with and without the FORM-HOI human-motion reference ($\greencheckmark$ and $\redxmark$ in Table~\ref{tab:humanoid-policy-learning}). Without the reference, CHORD~\cite{zhu2026learning} loses the supervision, initialization, and observations obtained from the reconstructed human reference. The policy directly commands SONIC latents and finger targets from a generic robot initialization, while retaining object-trajectory tracking and adding generic contact, progress, and reaching rewards from~\cite{lin2025sim} in place of explicit timed contact guidance. H2S2R~\cite{lum2025crossing} without the human reference uses the same object-only observation and action interface and generic robot initialization, but no generic contact supervision. Each configuration is trained on three randomly sampled sequences for each of the 96 objects across three training seeds per sequence for a total of 3,456 training runs. Each trained policy is then evaluated across 4,096 environments.

Following CHORD~\cite{zhu2026learning}, we report four object-tracking metrics: the ADD-AUC of DexMachina~\cite{mandi2025dexmachina} with thresholds from 1 to 9\,cm (AUC), the success rates of CHORD (\mbox{CHORD-SR$_{\mathrm{obj}}$}) and SPIDER~\cite{pan2025spider} (SP-SR), and the mean error of six object keypoints placed at $\pm5$\,cm along the object axes (MPPE~\cite{zhu2026learning}). \mbox{CHORD-SR$_{\mathrm{obj}}$} counts only object errors, which must stay within 10\,cm and $40^\circ$. 

\begin{table}[t]
\centering
\fontsize{7.5}{9}\selectfont
\setlength{\tabcolsep}{1.4pt}
\renewcommand{\arraystretch}{1.12}
\newcommand{\hplsd}[1]{{\fontsize{6.5}{9}\selectfont\color{gray}$\pm$#1}}
\begin{NiceTabular*}{\columnwidth}{@{\extracolsep{\fill}}lcrrrr@{}}
\CodeBefore
\rectanglecolor{formhoirow}{3-2}{3-6} %
\rectanglecolor{formhoirow}{5-2}{5-6} %
\Body
  \toprule
  \multirow{2}{*}{Method} & FORM-HOI & AUC & CHORD- & SP-SR & MPPE \\
   & Human Ref. & $\uparrow$ & SR$_{\mathrm{obj}}$ (\%)$\uparrow$ & (\%)$\uparrow$ & (cm)$\downarrow$ \\
  \midrule
  \multirow{2}{*}{CHORD~\cite{zhu2026learning}} & $\greencheckmark$ & \textbf{0.51}~\hplsd{0.006} & \textbf{78.3}~\hplsd{1.2} & \textbf{73.9}~\hplsd{1.6} & \textbf{13.1}~\hplsd{1.1} \\
   & $\redxmark$ & 0.28~\hplsd{0.002} & 10.7~\hplsd{0.6} & 10.0~\hplsd{0.9} & 47.6~\hplsd{0.2} \\
  \midrule
  \multirow{2}{*}{H2S2R~\cite{lum2025crossing}} & $\greencheckmark$ & \textbf{0.57}~\hplsd{0.012} & \textbf{46.6}~\hplsd{2.7} & \textbf{46.3}~\hplsd{2.5} & \textbf{33.8}~\hplsd{1.0} \\
   & $\redxmark$ & 0.27~\hplsd{0.001} & 8.7~\hplsd{0.2} & 8.4~\hplsd{0.2} & 48.7~\hplsd{0.1} \\
  \bottomrule
\end{NiceTabular*}
\vspace{-10pt}
\caption{\textbf{Humanoid policy learning on FORM-HOI.} Each row contains 288 sequences (3 sequences per object, 96 objects) and three training seeds. We report mean $\pm$ std across seed-level sequence averages. ``FORM-HOI Human Ref.'' marks whether human-motion reference from our FORM-HOI dataset is used.}\label{tab:humanoid-policy-learning}
\vspace{-10pt}
\end{table}

\boldparagraphstart{Results.} As shown in Table~\ref{tab:humanoid-policy-learning}, the FORM-HOI human reference makes humanoid policy learning substantially more reliable for both methods. The gain is largest for CHORD~\cite{zhu2026learning}, which reasons jointly about the human and the object by supervising the policy with the reference motion and its contacts, while H2S2R~\cite{lum2025crossing} uses the reference only to initialize each training episode.

\section{Conclusion}

We introduced FORM-HOI, a large-scale 4D dataset of whole-body human-object interactions, captured without markers or wearable sensors, annotated automatically with vision foundation models, and checked by a lightweight human review. Its annotations closely match marker-based motion capture, while its interactions are also retargeted to a humanoid robot and executed in physics simulation. Training with FORM-HOI improves 4D HOI reconstruction, motion forecasting, and humanoid policy learning.

\ifwithappendix\else\formhoiacknowledgments\fi %

\section*{LLM Usage Statement}
We used the coding assistants Claude Code~\cite{anthropic2026claudecode} and Codex~\cite{openai2026codex}, which are based on large language models, while developing this project. They assisted in editing text, checking grammar, and fixing typos when writing this paper. They wrote the scripts that compute the dataset statistics and render figures from our data. They assisted in surveying related work. In our pipeline, a \mbox{GPT-6}~\cite{openai2026gpt6astra} agent repairs the geometry of each object mesh and assigns its physical parameters for simulation. The authors checked all text, numbers, and figures, and take full responsibility for the content.

{
    \small
    \bibliographystyle{ieeenat_fullname}
    \bibliography{main,ref}
}

\makeatletter
\edef\@currentlabel{\the\c@figure}\label{main:last-figure}
\edef\@currentlabel{\the\c@table}\label{main:last-table}
\makeatother

\end{document}

%% file: preamble.tex
\usepackage{microtype}

\usepackage{titletoc}
\titlecontents{suppsection}[0pt]{\addvspace{2pt}\bfseries}{\textcolor{nvidiagreen}{\thecontentslabel}\hskip 1em}{}{\titlerule*[0.6pc]{.}\contentspage}
\titlecontents{suppsubsection}[1.2em]{}{\textcolor{nvidiagreen}{\thecontentslabel}\hskip 1em}{}{\titlerule*[0.6pc]{.}\contentspage}

\newcommand{\nvidiaaffil}{\iftoggle{cvprfinal}{\iftoggle{cvprpagenumbers}{\raisebox{-0.154\height}{\includegraphics[height=1em]{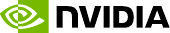}}}{NVIDIA}}{NVIDIA}}

\newcommand{\formhoiacknowledgments}{\iftoggle{cvprfinal}{\section*{Acknowledgments}
We thank Jun Saito, Peter Varvak, Jack Zhang, Tianwei Shen, Ayush Ghosh, Ashley Chow, Naema Bhatti, Vishal Kulkarni, Jazmin Sanchez, Temo Liu, Jesse Yang, Peter Lee, Rishita Thota, Korak Sengupta, Jeremy Chimienti, Jenna Diamond, Jessica Oraegbu, and Romina Iranmanesh for their helpful advice and support throughout this project.\par}{}}

\makeatletter
\g@addto@macro\normalsize{\setlength\abovedisplayskip{0pt}\setlength\belowdisplayskip{0pt}\setlength\abovedisplayshortskip{0pt}\setlength\belowdisplayshortskip{0pt}}
\makeatother

\patchcmd{\abstract}{\vspace*{12pt}}{\vspace*{2pt}}{}{\errmessage{preamble.tex: could not patch the space under the Abstract heading}}

%% file: main.bbl
\begin{thebibliography}{94}
\providecommand{\natexlab}[1]{#1}
\providecommand{\url}[1]{\texttt{#1}}
\expandafter\ifx\csname urlstyle\endcsname\relax
  \providecommand{\doi}[1]{doi: #1}\else
  \providecommand{\doi}{doi: \begingroup \urlstyle{rm}\Url}\fi

\bibitem[{Anthropic}(2026)]{anthropic2026claudecode}
{Anthropic}.
\newblock {Claude Code}.
\newblock \url{https://claude.com/product/claude-code}, 2026.
\newblock Accessed Nov. 10, 2026.

\bibitem[Banerjee et~al.(2025)Banerjee, Shkodrani, Moulon, Hampali, Han, Zhang,
  Zhang, Fountain, Miller, Basol, Newcombe, Wang, Engel, and
  Hodan]{banerjee2025hot3d}
Prithviraj Banerjee, Sindi Shkodrani, Pierre Moulon, Shreyas Hampali, Shangchen
  Han, Fan Zhang, Linguang Zhang, Jade Fountain, Edward Miller, Selen Basol,
  Richard Newcombe, Robert Wang, Jakob~Julian Engel, and Tomas Hodan.
\newblock {HOT3D: Hand and Object Tracking in 3D from Egocentric Multi-View
  Videos}.
\newblock In \emph{Proceedings of the IEEE/CVF Conference on Computer Vision
  and Pattern Recognition (CVPR)}, pages 7061--7071, 2025.

\bibitem[Bhatnagar et~al.(2022)Bhatnagar, Xie, Petrov, Sminchisescu, Theobalt,
  and Pons-Moll]{bhatnagar2022behave}
Bharat~Lal Bhatnagar, Xianghui Xie, Ilya~A. Petrov, Cristian Sminchisescu,
  Christian Theobalt, and Gerard Pons-Moll.
\newblock {BEHAVE: Dataset and Method for Tracking Human Object Interactions}.
\newblock In \emph{Proceedings of the IEEE/CVF Conference on Computer Vision
  and Pattern Recognition (CVPR)}, pages 15935--15946, 2022.

\bibitem[Brahmbhatt et~al.(2020)Brahmbhatt, Tang, Twigg, Kemp, and
  Hays]{brahmbhatt2020contactpose}
Samarth Brahmbhatt, Chengcheng Tang, Christopher~D. Twigg, Charles~C. Kemp, and
  James Hays.
\newblock {{ContactPose: A Dataset of Grasps with Object Contact and Hand
  Pose}}.
\newblock In \emph{European Conference on Computer Vision (ECCV)}, 2020.

\bibitem[Cao et~al.(2026{\natexlab{a}})Cao, Wu, Cui, Xu, Pei, Chen, and
  Xu]{cao2026weave}
Liu Cao, Xingze Wu, Jingzhi Cui, Botian Xu, Mingzhi Pei, Ruoqu Chen, and Mengdi
  Xu.
\newblock {WEAVE: Learning Whole-Body Dexterous Loco-Manipulation from
  Human-Object Interactions}.
\newblock \emph{arXiv preprint arXiv:2609.16683}, 2026{\natexlab{a}}.

\bibitem[Cao et~al.(2026{\natexlab{b}})Cao, Xie, Wen, Yao, Liu, Huang, Liao,
  Wang, Liu, Tian, Su, Zhuo, Tao, Wang, Pan, and Liu]{cao2026acedata}
Yukang Cao, Haozhe Xie, Beichen Wen, Runmao Yao, Yinghao Liu, Yue Huang,
  Zhichao Liao, Yunxiang Wang, Haiheng Liu, Xingshun Tian, Dawei Su, Long Zhuo,
  Dacheng Tao, Xiaogang Wang, Liang Pan, and Ziwei Liu.
\newblock {ACE-Data-0}: Human-centric ambient capture as embodied data engine.
\newblock \emph{arXiv preprint arXiv:2607.28625}, 2026{\natexlab{b}}.

\bibitem[Carion et~al.(2026)Carion, Gustafson, Hu, Debnath, Hu, Suris, Ryali,
  Alwala, Khedr, Huang, Lei, Ma, Guo, Kalla, Marks, Greer, Wang, Sun,
  R{\"a}dle, Afouras, Mavroudi, Xu, Wu, Zhou, Momeni, Hazra, Ding, Vaze,
  Porcher, Li, Li, Kamath, Cheng, Doll{\'a}r, Ravi, Saenko, Zhang, and
  Feichtenhofer]{carion2025sam3}
Nicolas Carion, Laura Gustafson, Yuan-Ting Hu, Shoubhik Debnath, Ronghang Hu,
  Didac Suris, Chaitanya Ryali, Kalyan~Vasudev Alwala, Haitham Khedr, Andrew
  Huang, Jie Lei, Tengyu Ma, Baishan Guo, Arpit Kalla, Markus Marks, Joseph
  Greer, Meng Wang, Peize Sun, Roman R{\"a}dle, Triantafyllos Afouras,
  Effrosyni Mavroudi, Katherine Xu, Tsung-Han Wu, Yu Zhou, Liliane Momeni,
  Rishi Hazra, Shuangrui Ding, Sagar Vaze, Francois Porcher, Feng Li, Siyuan
  Li, Aishwarya Kamath, Ho~Kei Cheng, Piotr Doll{\'a}r, Nikhila Ravi, Kate
  Saenko, Pengchuan Zhang, and Christoph Feichtenhofer.
\newblock {SAM} 3: Segment anything with concepts.
\newblock In \emph{International Conference on Learning Representations
  (ICLR)}, 2026.

\bibitem[Casiez et~al.(2012)Casiez, Roussel, and Vogel]{casiez2012one}
G{\'e}ry Casiez, Nicolas Roussel, and Daniel Vogel.
\newblock 1~{\texteuro} filter: A simple speed-based low-pass filter for noisy
  input in interactive systems.
\newblock In \emph{Proceedings of the SIGCHI Conference on Human Factors in
  Computing Systems (CHI)}, pages 2527--2530, 2012.

\bibitem[Chao et~al.(2021)Chao, Yang, Xiang, Molchanov, Handa, Tremblay,
  Narang, Van~Wyk, Iqbal, Birchfield, Kautz, and Fox]{chao2021dexycb}
Yu-Wei Chao, Wei Yang, Yu Xiang, Pavlo Molchanov, Ankur Handa, Jonathan
  Tremblay, Yashraj~S. Narang, Karl Van~Wyk, Umar Iqbal, Stan Birchfield, Jan
  Kautz, and Dieter Fox.
\newblock {{DexYCB: A Benchmark for Capturing Hand Grasping of Objects}}.
\newblock In \emph{Proceedings of the IEEE/CVF Conference on Computer Vision
  and Pattern Recognition (CVPR)}, pages 9044--9053, 2021.

\bibitem[Cho et~al.(2024)Cho, Lee, Yi, Kim, Woo, Kim, Ha, Lee, Ryu, Woo, and
  Kim]{cho2024hograspnet}
Woojin Cho, Jihyun Lee, Minjae Yi, Minje Kim, Taeyun Woo, Donghwan Kim, Taewook
  Ha, Hyokeun Lee, Je-Hwan Ryu, Woontack Woo, and Tae-Kyun Kim.
\newblock {{Dense Hand-Object(HO) GraspNet with Full Grasping Taxonomy and
  Dynamics}}.
\newblock In \emph{European Conference on Computer Vision (ECCV)}, 2024.

\bibitem[Cong et~al.(2026)Cong, Xing, Pokhariya, Fu, and
  Sridhar]{cong2026dytact}
Xiaoyan Cong, Angela Xing, Chandradeep Pokhariya, Rao Fu, and Srinath Sridhar.
\newblock {{DyTact}: Capturing Dynamic Contacts in Hand-Object Manipulation}.
\newblock In \emph{International Conference on 3D Vision (3DV)}, 2026.

\bibitem[Cseke et~al.(2025)Cseke, Tripathi, Dwivedi, Lakshmipathy, Chatterjee,
  Black, and Tzionas]{cseke2025pico}
Alp\'ar Cseke, Shashank Tripathi, Sai~Kumar Dwivedi, Arjun~S. Lakshmipathy,
  Agniv Chatterjee, Michael~J. Black, and Dimitrios Tzionas.
\newblock {PICO: Reconstructing 3D People In Contact with Objects}.
\newblock In \emph{Proceedings of the IEEE/CVF Conference on Computer Vision
  and Pattern Recognition (CVPR)}, pages 1783--1794, 2025.

\bibitem[Damen et~al.(2022)Damen, Doughty, Farinella, Furnari, Kazakos, Ma,
  Moltisanti, Munro, Perrett, Price, and Wray]{damen2022rescaling}
Dima Damen, Hazel Doughty, Giovanni~Maria Farinella, Antonino Furnari,
  Evangelos Kazakos, Jian Ma, Davide Moltisanti, Jonathan Munro, Toby Perrett,
  Will Price, and Michael Wray.
\newblock Rescaling egocentric vision: Collection, pipeline and challenges for
  {EPIC-KITCHENS-100}.
\newblock \emph{International Journal of Computer Vision}, 130:\penalty0
  33--55, 2022.

\bibitem[Fan et~al.(2023)Fan, Taheri, Tzionas, Kocabas, Kaufmann, Black, and
  Hilliges]{fan2023arctic}
Zicong Fan, Omid Taheri, Dimitrios Tzionas, Muhammed Kocabas, Manuel Kaufmann,
  Michael~J. Black, and Otmar Hilliges.
\newblock {ARCTIC: A Dataset for Dexterous Bimanual Hand-Object Manipulation}.
\newblock In \emph{Proceedings of the IEEE/CVF Conference on Computer Vision
  and Pattern Recognition (CVPR)}, pages 12943--12954, 2023.

\bibitem[Ferguson et~al.(2025)Ferguson, Osman, Bescos, Stoll, Twigg, Lassner,
  Otte, Vignola, Prada, Bogo, Santesteban, Romero, Zarate, Lee, Park, Yang,
  Doublestein, Venkateshan, Kitani, Kavan, {Dal Farra}, Hu, Cioffi, Fabris,
  Ranieri, Modarres, Kadlecek, Khirodkar, Abdrashitov, Pr{\'e}vost,
  Rajbhandari, Mallet, Pearsall, Kao, Kumar, Parrish, Yu, Saito, Shiratori,
  Wang, Tung, Xu, Dong, Chen, Xu, Ye, and Jiang]{MHR:2025}
Aaron Ferguson, Ahmed A.~A. Osman, Berta Bescos, Carsten Stoll, Chris Twigg,
  Christoph Lassner, David Otte, Eric Vignola, Fabian Prada, Federica Bogo,
  Igor Santesteban, Javier Romero, Jenna Zarate, Jeongseok Lee, Jinhyung Park,
  Jinlong Yang, John Doublestein, Kishore Venkateshan, Kris Kitani, Ladislav
  Kavan, Marco {Dal Farra}, Matthew Hu, Matthew Cioffi, Michael Fabris, Michael
  Ranieri, Mohammad Modarres, Petr Kadlecek, Rawal Khirodkar, Rinat
  Abdrashitov, Romain Pr{\'e}vost, Roman Rajbhandari, Ronald Mallet, Russell
  Pearsall, Sandy Kao, Sanjeev Kumar, Scott Parrish, Shoou-I Yu, Shunsuke
  Saito, Takaaki Shiratori, Te-Li Wang, Tony Tung, Yichen Xu, Yuan Dong, Yuhua
  Chen, Yuanlu Xu, Yuting Ye, and Zhongshi Jiang.
\newblock {MHR}: Momentum human rig.
\newblock \emph{arXiv preprint arXiv:2511.15586}, 2025.

\bibitem[Fu et~al.(2025)Fu, Zhang, Jiang, Fu, Funk, Ritchie, and
  Sridhar]{fu2025gigahands}
Rao Fu, Dingxi Zhang, Alex Jiang, Wanjia Fu, Austin Funk, Daniel Ritchie, and
  Srinath Sridhar.
\newblock {{GigaHands: A Massive Annotated Dataset of Bimanual Hand
  Activities}}.
\newblock In \emph{Proceedings of the IEEE/CVF Conference on Computer Vision
  and Pattern Recognition (CVPR)}, pages 17461--17474, 2025.

\bibitem[Garcia-Hernando et~al.(2018)Garcia-Hernando, Yuan, Baek, and
  Kim]{garciahernando2018fpha}
Guillermo Garcia-Hernando, Shanxin Yuan, Seungryul Baek, and Tae-Kyun Kim.
\newblock {{First-Person Hand Action Benchmark with RGB-D Videos and 3D Hand
  Pose Annotations}}.
\newblock In \emph{Proceedings of the IEEE Conference on Computer Vision and
  Pattern Recognition (CVPR)}, pages 409--419, 2018.

\bibitem[Geman and McClure(1987)]{geman1987statistical}
Stuart Geman and Donald~E. McClure.
\newblock Statistical methods for tomographic image reconstruction.
\newblock \emph{Bulletin of the International Statistical Institute},
  52\penalty0 (4):\penalty0 5--21, 1987.

\bibitem[Guzov et~al.(2024)Guzov, Chibane, Marin, He, Saracoglu, Sattler, and
  Pons-Moll]{guzov2024ireplica}
Vladimir Guzov, Julian Chibane, Riccardo Marin, Yannan He, Yunus Saracoglu,
  Torsten Sattler, and Gerard Pons-Moll.
\newblock Interaction replica: Tracking human-object interaction and scene
  changes from human motion.
\newblock In \emph{Proceedings of the International Conference on 3D Vision
  (3DV)}, 2024.

\bibitem[Hampali et~al.(2020)Hampali, Rad, Oberweger, and
  Lepetit]{hampali2020honnotate}
Shreyas Hampali, Mahdi Rad, Markus Oberweger, and Vincent Lepetit.
\newblock {{HOnnotate: A Method for 3D Annotation of Hand and Object Poses}}.
\newblock In \emph{Proceedings of the IEEE/CVF Conference on Computer Vision
  and Pattern Recognition (CVPR)}, 2020.

\bibitem[Hampali et~al.(2022)Hampali, Sarkar, Rad, and
  Lepetit]{hampali2022keypoint}
Shreyas Hampali, Sayan~Deb Sarkar, Mahdi Rad, and Vincent Lepetit.
\newblock {{Keypoint Transformer: Solving Joint Identification in Challenging
  Hands and Object Interactions for Accurate 3D Pose Estimation}}.
\newblock In \emph{Proceedings of the IEEE/CVF Conference on Computer Vision
  and Pattern Recognition (CVPR)}, pages 11090--11100, 2022.

\bibitem[Huang et~al.(2022)Huang, Taheri, Black, and
  Tzionas]{huang2022intercap}
Yinghao Huang, Omid Taheri, Michael~J. Black, and Dimitrios Tzionas.
\newblock {InterCap}: Joint markerless {3D} tracking of humans and objects in
  interaction.
\newblock In \emph{German Conference on Pattern Recognition (GCPR)}, pages
  281--299. Springer, 2022.

\bibitem[Huang et~al.(2024)Huang, Taheri, Black, and
  Tzionas]{huang2024intercap}
Yinghao Huang, Omid Taheri, Michael~J. Black, and Dimitrios Tzionas.
\newblock {InterCap: Joint Markerless 3D Tracking of Humans and Objects in
  Interaction from Multi-view RGB-D Images}.
\newblock \emph{International Journal of Computer Vision}, 132\penalty0
  (7):\penalty0 2551--2566, 2024.

\bibitem[Jiang et~al.(2023)Jiang, Liu, Cao, Cui, Zhang, Chen, Wang, Zhu, and
  Huang]{jiang2023chairs}
Nan Jiang, Tengyu Liu, Zhexuan Cao, Jieming Cui, Zhiyuan Zhang, Yixin Chen, He
  Wang, Yixin Zhu, and Siyuan Huang.
\newblock {Full-Body Articulated Human-Object Interaction}.
\newblock In \emph{Proceedings of the IEEE/CVF International Conference on
  Computer Vision (ICCV)}, pages 9365--9376, 2023.

\bibitem[Jiang et~al.(2024{\natexlab{a}})Jiang, He, Wang, Li, Chen, Huang, and
  Zhu]{jiang2024lingo}
Nan Jiang, Zimo He, Zi Wang, Hongjie Li, Yixin Chen, Siyuan Huang, and Yixin
  Zhu.
\newblock {{Autonomous Character-Scene Interaction Synthesis from Text
  Instruction}}.
\newblock In \emph{ACM SIGGRAPH Asia 2024 Conference Papers}, pages 1--11,
  2024{\natexlab{a}}.

\bibitem[Jiang et~al.(2024{\natexlab{b}})Jiang, Zhang, Li, Ma, Wang, Chen, Liu,
  Zhu, and Huang]{jiang2024trumans}
Nan Jiang, Zhiyuan Zhang, Hongjie Li, Xiaoxuan Ma, Zan Wang, Yixin Chen, Tengyu
  Liu, Yixin Zhu, and Siyuan Huang.
\newblock {{Scaling Up Dynamic Human-Scene Interaction Modeling}}.
\newblock In \emph{Proceedings of the IEEE/CVF Conference on Computer Vision
  and Pattern Recognition (CVPR)}, pages 1737--1747, 2024{\natexlab{b}}.

\bibitem[Kim et~al.(2025)Kim, Kim, Na, and Joo]{kim2025parahome}
Jeonghwan Kim, Jisoo Kim, Jeonghyeon Na, and Hanbyul Joo.
\newblock {{ParaHome: Parameterizing Everyday Home Activities Towards 3D
  Generative Modeling of Human-Object Interactions}}.
\newblock In \emph{Proceedings of the IEEE/CVF Conference on Computer Vision
  and Pattern Recognition (CVPR)}, pages 1816--1828, 2025.

\bibitem[Kogashi et~al.(2026)Kogashi, Cherian, and Kuo]{kogashi2026mmhoi}
Kaen Kogashi, Anoop Cherian, and Meng-Yu~Jennifer Kuo.
\newblock {{MMHOI: Modeling Complex 3D Multi-Human Multi-Object Interactions}}.
\newblock In \emph{Proceedings of the IEEE/CVF Winter Conference on
  Applications of Computer Vision (WACV)}, pages 1512--1521, 2026.

\bibitem[Krebs et~al.(2021)Krebs, Meixner, Patzer, and
  Asfour]{krebs2021kitbimanual}
Franziska Krebs, Andre Meixner, Isabel Patzer, and Tamim Asfour.
\newblock {{The KIT Bimanual Manipulation Dataset}}.
\newblock In \emph{IEEE-RAS International Conference on Humanoid Robots
  (Humanoids)}, pages 499--506, 2021.

\bibitem[Kwon et~al.(2021)Kwon, Tekin, St\"uhmer, Bogo, and
  Pollefeys]{kwon2021h2o}
Taein Kwon, Bugra Tekin, Jan St\"uhmer, Federica Bogo, and Marc Pollefeys.
\newblock {{H2O: Two Hands Manipulating Objects for First Person Interaction
  Recognition}}.
\newblock In \emph{Proceedings of the IEEE/CVF International Conference on
  Computer Vision (ICCV)}, pages 10138--10148, 2021.

\bibitem[Li et~al.(2023)Li, Wu, and Liu]{li2023omomo}
Jiaman Li, Jiajun Wu, and C.~Karen Liu.
\newblock {{Object Motion Guided Human Motion Synthesis}}.
\newblock \emph{ACM Transactions on Graphics}, 42\penalty0 (6), 2023.

\bibitem[Li et~al.(2026)Li, Hu, Zhang, Jiang, Jin, Chen, Wang, and
  Ban]{li2026policyasdata}
Shujia Li, Jianshu Hu, Haiyu Zhang, Yunpeng Jiang, Haoyuan Jin, Xinyuan Chen,
  Yaohui Wang, and Yutong Ban.
\newblock {{Policy-as-Data: Learning Generalizable HOI Diffusion Models from
  Simulated Physics}}.
\newblock \emph{arXiv preprint arXiv:2606.22806}, 2026.

\bibitem[Lim et~al.(2026)Lim, Ha, Cha, Cho, Choi, Jeon, Kim, Kim, and
  Joo]{lim2026hrdexdb}
Jongbin Lim, Taeyun Ha, Seongho Cha, Kanghyeon Cho, Mingi Choi, Subin Jeon,
  Jisoo Kim, Byungjun Kim, and Hanbyul Joo.
\newblock {{HRDexDB}: A 4D Dexterous Grasping Dataset Across Human and Multiple
  Robot Embodiments}.
\newblock \emph{arXiv preprint arXiv:2604.14944}, 2026.

\bibitem[Lin et~al.(2025)Lin, Sachdev, Fan, Malik, and Zhu]{lin2025sim}
Toru Lin, Kartik Sachdev, Linxi Fan, Jitendra Malik, and Yuke Zhu.
\newblock Sim-to-real reinforcement learning for vision-based dexterous
  manipulation on humanoids.
\newblock In \emph{Conference on Robot Learning (CoRL)}, pages 4926--4940,
  2025.

\bibitem[Liu et~al.(2024{\natexlab{a}})Liu, Zeng, Ren, Li, Zhang, Yang, Jiang,
  Li, Yang, Su, Zhu, and Zhang]{liu2023grounding}
Shilong Liu, Zhaoyang Zeng, Tianhe Ren, Feng Li, Hao Zhang, Jie Yang, Qing
  Jiang, Chunyuan Li, Jianwei Yang, Hang Su, Jun Zhu, and Lei Zhang.
\newblock {Grounding DINO}: Marrying {DINO} with grounded pre-training for
  open-set object detection.
\newblock In \emph{European Conference on Computer Vision (ECCV)}, pages
  38--55, 2024{\natexlab{a}}.

\bibitem[Liu et~al.(2022)Liu, Liu, Jiang, Lyu, Wan, Shen, Liang, Fu, Wang, and
  Yi]{liu2022hoi4d}
Yunze Liu, Yun Liu, Che Jiang, Kangbo Lyu, Weikang Wan, Hao Shen, Boqiang
  Liang, Zhoujie Fu, He Wang, and Li Yi.
\newblock {HOI4D: A 4D Egocentric Dataset for Category-Level Human-Object
  Interaction}.
\newblock In \emph{Proceedings of the IEEE/CVF Conference on Computer Vision
  and Pattern Recognition (CVPR)}, pages 21013--21022, 2022.

\bibitem[Liu et~al.(2024{\natexlab{b}})Liu, Yang, Si, Liu, Li, Zhang, Liu, and
  Yi]{liu2024taco}
Yun Liu, Haolin Yang, Xu Si, Ling Liu, Zipeng Li, Yuxiang Zhang, Yebin Liu, and
  Li Yi.
\newblock {{TACO: Benchmarking Generalizable Bimanual Tool-ACtion-Object
  Understanding}}.
\newblock In \emph{Proceedings of the IEEE/CVF Conference on Computer Vision
  and Pattern Recognition (CVPR)}, pages 21740--21751, 2024{\natexlab{b}}.

\bibitem[Liu et~al.(2025)Liu, Zhang, Xing, Tang, Yang, and Yi]{liu2025core4d}
Yun Liu, Chengwen Zhang, Ruofan Xing, Bingda Tang, Bowen Yang, and Li Yi.
\newblock {CORE4D: A 4D Human-Object-Human Interaction Dataset for
  Collaborative Object REarrangement}.
\newblock In \emph{Proceedings of the IEEE/CVF Conference on Computer Vision
  and Pattern Recognition (CVPR)}, pages 1769--1782, 2025.

\bibitem[Loper et~al.(2015)Loper, Mahmood, Romero, Pons-Moll, and
  Black]{loper2015smpl}
Matthew Loper, Naureen Mahmood, Javier Romero, Gerard Pons-Moll, and Michael~J.
  Black.
\newblock {SMPL: A Skinned Multi-Person Linear Model}.
\newblock \emph{ACM Transactions on Graphics}, 34\penalty0 (6):\penalty0 1--16,
  2015.

\bibitem[Lu et~al.(2025)Lu, Huang, Bhattacharya, Huang, and Zhou]{lu2025humoto}
Jiaxin Lu, Chun-Hao~Paul Huang, Uttaran Bhattacharya, Qixing Huang, and Yi
  Zhou.
\newblock {{HUMOTO: A 4D Dataset of Mocap Human Object Interactions}}.
\newblock In \emph{Proceedings of the IEEE/CVF International Conference on
  Computer Vision (ICCV)}, pages 10886--10897, 2025.

\bibitem[Lum et~al.(2025)Lum, Lee, Liu, and Bohg]{lum2025crossing}
Tyler Ga~Wei Lum, Olivia~Y. Lee, C.~Karen Liu, and Jeannette Bohg.
\newblock Crossing the human-robot embodiment gap with sim-to-real {RL} using
  one human demonstration.
\newblock In \emph{Conference on Robot Learning (CoRL)}, pages 4418--4441,
  2025.

\bibitem[Luo et~al.(2026)Luo, Yuan, Wang, Li, Casta\~neda, Chen, Cao, Li,
  Minor, Ben, Park, Sami, Wang, Da, Ding, Hogg, Song, Lim, Jeong, He, Xue,
  Xiao, Yuen, Kautz, Chang, Iqbal, Fan, and Zhu]{luo2025sonic}
Zhengyi Luo, Ye Yuan, Tingwu Wang, Chenran Li, Fernando Casta\~neda, Sirui
  Chen, Zi-Ang Cao, Jiefeng Li, David Minor, Qingwei Ben, Jinhyung Park, David
  Sami, Zi Wang, Xingye Da, Runyu Ding, Cyrus Hogg, Lina Song, Edy Lim, Eugene
  Jeong, Tairan He, Haoru Xue, Wenli Xiao, Simon Yuen, Jan Kautz, Yan Chang,
  Umar Iqbal, Linxi~{``Jim''} Fan, and Yuke Zhu.
\newblock {SONIC: Supersizing Motion Tracking for Natural Humanoid Whole-Body
  Control}.
\newblock \emph{Science Robotics}, 11\penalty0 (117):\penalty0 eaed4592, 2026.

\bibitem[Lv et~al.(2024)Lv, Xu, Yan, Jin, Xu, Wu, Liu, Li, Bi, Zeng, and
  Yang]{lv2024himo}
Xintao Lv, Liang Xu, Yichao Yan, Xin Jin, Congsheng Xu, Shuwen Wu, Yifan Liu,
  Lincheng Li, Mengxiao Bi, Wenjun Zeng, and Xiaokang Yang.
\newblock {{HIMO: A New Benchmark for Full-Body Human Interacting with Multiple
  Objects}}.
\newblock In \emph{European Conference on Computer Vision (ECCV)}, pages
  300--318, 2024.

\bibitem[Mandi et~al.(2026)Mandi, Hou, Fox, Narang, Mandlekar, and
  Song]{mandi2025dexmachina}
Zhao Mandi, Yifan Hou, Dieter Fox, Yashraj Narang, Ajay Mandlekar, and Shuran
  Song.
\newblock {DexMachina: Functional Retargeting for Bimanual Dexterous
  Manipulation}.
\newblock In \emph{International Conference on Machine Learning (ICML)}, pages
  86198--86213, 2026.

\bibitem[Mittal et~al.(2025)Mittal, Roth, Tigue, Richard, Zhang, Du,
  Serrano-Munoz, Yao, Zurbr{\"u}gg, Rudin, et~al.]{mittal2025isaac}
Mayank Mittal, Pascal Roth, James Tigue, Antoine Richard, Octi Zhang, Peter Du,
  Antonio Serrano-Munoz, Xinjie Yao, Ren{\'e} Zurbr{\"u}gg, Nikita Rudin,
  et~al.
\newblock Isaac lab: A gpu-accelerated simulation framework for multi-modal
  robot learning.
\newblock \emph{arXiv preprint arXiv:2511.04831}, 2025.

\bibitem[{OpenAI}(2026{\natexlab{a}})]{openai2026codex}
{OpenAI}.
\newblock {Codex}.
\newblock \url{https://openai.com/codex/}, 2026{\natexlab{a}}.
\newblock Accessed Nov. 10, 2026.

\bibitem[{OpenAI}(2026{\natexlab{b}})]{openai2026gpt6astra}
{OpenAI}.
\newblock {GPT-6 Astra} system card.
\newblock \url{https://deploymentsafety.openai.com/gpt-6-astra},
  2026{\natexlab{b}}.
\newblock Published Sep. 3, 2026, accessed Nov. 13, 2026.

\bibitem[Pan et~al.(2025)Pan, Wang, Qi, Urain, Liu, Bharadhwaj, Sharma, Wu,
  Shi, Malik, and Hogan]{pan2025spider}
Chaoyi Pan, Changhao Wang, Haozhi Qi, Julen Urain, Zixi Liu, Homanga
  Bharadhwaj, Akash Sharma, Tingfan Wu, Guanya Shi, Jitendra Malik, and
  Francois Hogan.
\newblock {SPIDER: Scalable Physics-Informed Dexterous Retargeting}.
\newblock \emph{arXiv preprint arXiv:2511.09484}, 2025.

\bibitem[Pan et~al.(2023)Pan, Charron, Yang, Peters, Whelan, Kong, Parkhi,
  Newcombe, and Ren]{pan2023adt}
Xiaqing Pan, Nicholas Charron, Yongqian Yang, Scott Peters, Thomas Whelan, Chen
  Kong, Omkar Parkhi, Richard Newcombe, and Yuheng~(Carl) Ren.
\newblock {{Aria Digital Twin: A New Benchmark Dataset for Egocentric 3D
  Machine Perception}}.
\newblock In \emph{Proceedings of the IEEE/CVF International Conference on
  Computer Vision (ICCV)}, pages 20133--20143, 2023.

\bibitem[Peng et~al.(2026)Peng, Chen, Gu, Matsuki, Dou, Shen, Kong, Zhang, and
  Shen]{peng2026hostpg}
Bo Peng, Xu Chen, Yi Gu, Hidenobu Matsuki, Mingsong Dou, Jingjing Shen, Deying
  Kong, Juyong Zhang, and Zhengyang Shen.
\newblock High-fidelity {4D} hand-object capture via multi-view spatiotemporal
  tracking and physics-aware {Gaussians}.
\newblock \emph{arXiv preprint arXiv:2606.15908}, 2026.

\bibitem[Qian et~al.(2026)Qian, Chen, Xie, Ren, Chanrungmaneekul, Wang, Wen,
  Wei, and Hang]{qian2026robotok}
Howard Qian, Yiting Chen, Yunfei Xie, Kejia Ren, Podshara Chanrungmaneekul,
  Gaotian Wang, Bowen Wen, Chen Wei, and Kaiyu Hang.
\newblock {RoboTok}: A scalable data engine for internet demonstration video
  retrieval and dexterous manipulation learning.
\newblock \emph{arXiv preprint arXiv:2609.03199}, 2026.

\bibitem[Ravi et~al.(2025)Ravi, Gabeur, Hu, Hu, Ryali, Ma, Khedr, R{\"a}dle,
  Rolland, Gustafson, Mintun, Pan, Alwala, Carion, Wu, Girshick, Doll{\'a}r,
  and Feichtenhofer]{ravi2024sam2}
Nikhila Ravi, Valentin Gabeur, Yuan-Ting Hu, Ronghang Hu, Chaitanya Ryali,
  Tengyu Ma, Haitham Khedr, Roman R{\"a}dle, Chloe Rolland, Laura Gustafson,
  Eric Mintun, Junting Pan, Kalyan~Vasudev Alwala, Nicolas Carion, Chao-Yuan
  Wu, Ross Girshick, Piotr Doll{\'a}r, and Christoph Feichtenhofer.
\newblock {SAM 2}: Segment anything in images and videos.
\newblock In \emph{International Conference on Learning Representations
  (ICLR)}, 2025.

\bibitem[Rim et~al.(2026)Rim, Harris, Copple, Han, Xie, Shugurov, An, Wen,
  Wong, Hodan, and He]{rim2026show3d}
Patrick Rim, Kevin Harris, Braden Copple, Shangchen Han, Xu Xie, Ivan Shugurov,
  Sizhe An, He Wen, Alex Wong, Tomas Hodan, and Kun He.
\newblock {{SHOW3D: Capturing Scenes of 3D Hands and Objects in the Wild}}.
\newblock In \emph{Proceedings of the IEEE/CVF Conference on Computer Vision
  and Pattern Recognition (CVPR)}, pages 7111--7120, 2026.

\bibitem[Romero et~al.(2017)Romero, Tzionas, and Black]{romero2017mano}
Javier Romero, Dimitrios Tzionas, and Michael~J. Black.
\newblock {Embodied Hands: Modeling and Capturing Hands and Bodies Together}.
\newblock \emph{ACM Transactions on Graphics}, 36\penalty0 (6):\penalty0
  245:1--245:17, 2017.

\bibitem[Saito et~al.(2026)Saito, Li, de~Ruyter, Guerrero, Lim, Hassani,
  Blanco~Ribera, Moon, Dadela, Di~Lucca, Wang, Li, Kautz, Yuen, and
  Iqbal]{saito2026soma}
Jun Saito, Jiefeng Li, Michael de Ruyter, Miguel Guerrero, Edy Lim, Ehsan
  Hassani, Roger Blanco~Ribera, Hyejin Moon, Magdalena Dadela, Marco Di~Lucca,
  Qiao Wang, Xueting Li, Jan Kautz, Simon Yuen, and Umar Iqbal.
\newblock {SOMA}: Unifying parametric human body models.
\newblock \emph{arXiv preprint arXiv:2603.16858}, 2026.

\bibitem[Song et~al.(2026)Song, Kim, Cao, Lei, Yagi, and
  Kitani]{song2026contact4d}
Jyun-Ting Song, JungEun Kim, Jinkun Cao, Yu Lei, Takuma Yagi, and Kris Kitani.
\newblock {Contact4D: A Video Dataset for Whole-Body Human Motion and Finger
  Contact in Dexterous Operations}.
\newblock In \emph{International Conference on 3D Vision (3DV)}, pages
  904--914. IEEE, 2026.

\bibitem[Soraki et~al.(2026)Soraki, Bharadhwaj, Farhadi, and
  Mottaghi]{soraki2026objectforesight}
Rustin Soraki, Homanga Bharadhwaj, Ali Farhadi, and Roozbeh Mottaghi.
\newblock {ObjectForesight}: Predicting future {3D} object trajectories from
  human videos.
\newblock In \emph{European Conference on Computer Vision (ECCV)}, pages
  437--453, 2026.

\bibitem[Swamy et~al.(2023)Swamy, Leroy, Weinzaepfel, Baradel, Galaaoui,
  Br\'egier, Armando, Franco, and Rogez]{swamy2023showme}
Anilkumar Swamy, Vincent Leroy, Philippe Weinzaepfel, Fabien Baradel, Salma
  Galaaoui, Romain Br\'egier, Matthieu Armando, Jean-Sebastien Franco, and
  Gr\'egory Rogez.
\newblock {SHOWMe: Benchmarking Object-Agnostic Hand-Object 3D Reconstruction}.
\newblock In \emph{Proceedings of the IEEE/CVF International Conference on
  Computer Vision (ICCV) Workshops}, pages 1935--1944, 2023.

\bibitem[Taheri et~al.(2020)Taheri, Ghorbani, Black, and
  Tzionas]{taheri2020grab}
Omid Taheri, Nima Ghorbani, Michael~J. Black, and Dimitrios Tzionas.
\newblock {{GRAB: A Dataset of Whole-Body Human Grasping of Objects}}.
\newblock In \emph{European Conference on Computer Vision (ECCV)}, 2020.

\bibitem[Wang et~al.(2026)Wang, Ren, Morgan, Chen, Qian, Chanrungmaneekul, and
  Hang]{wang2026egoinfinity}
Gaotian Wang, Kejia Ren, Andrew Morgan, Yiting Chen, Howard~H. Qian, Podshara
  Chanrungmaneekul, and Kaiyu Hang.
\newblock {EgoInfinity}: A web-scale {4D} hand-object interaction data engine
  for any-view robot retargeting and video-to-action robot learning.
\newblock \emph{arXiv preprint arXiv:2606.17385}, 2026.

\bibitem[Wang et~al.(2025{\natexlab{a}})Wang, Zhang, Chao, Wen, Guo, and
  Xiang]{wang2025hocap}
Jikai Wang, Qifan Zhang, Yu-Wei Chao, Bowen Wen, Xiaohu Guo, and Yu Xiang.
\newblock {HO-Cap: A Capture System and Dataset for 3D Reconstruction and Pose
  Tracking of Hand-Object Interaction}.
\newblock In \emph{Advances in Neural Information Processing Systems
  (NeurIPS)}. Curran Associates, Inc., 2025{\natexlab{a}}.

\bibitem[Wang et~al.(2025{\natexlab{b}})Wang, Zuo, Lin, Wang, Cheng, Xie, Ling,
  and Song]{wang2025pahoi}
Ruiyan Wang, Lin Zuo, Zonghao Lin, Qiang Wang, Zhengxue Cheng, Rong Xie, Jun
  Ling, and Li Song.
\newblock {{PA-HOI: A Physics-Aware Human and Object Interaction Dataset}}.
\newblock In \emph{Proceedings of the 33rd ACM International Conference on
  Multimedia}, pages 12769--12775, 2025{\natexlab{b}}.

\bibitem[Wen et~al.(2023)Wen, Tremblay, Blukis, Tyree, M{\"u}ller, Evans, Fox,
  Kautz, and Birchfield]{wen2023bundlesdf}
Bowen Wen, Jonathan Tremblay, Valts Blukis, Stephen Tyree, Thomas M{\"u}ller,
  Alex Evans, Dieter Fox, Jan Kautz, and Stan Birchfield.
\newblock {BundleSDF}: Neural {6-DoF} tracking and {3D} reconstruction of
  unknown objects.
\newblock In \emph{Proceedings of the IEEE/CVF Conference on Computer Vision
  and Pattern Recognition (CVPR)}, pages 606--617, 2023.

\bibitem[Wen et~al.(2024)Wen, Yang, Kautz, and
  Birchfield]{foundationposewen2024}
Bowen Wen, Wei Yang, Jan Kautz, and Stan Birchfield.
\newblock {FoundationPose}: Unified {6D} pose estimation and tracking of novel
  objects.
\newblock In \emph{Proceedings of the IEEE/CVF Conference on Computer Vision
  and Pattern Recognition (CVPR)}, pages 17868--17879, 2024.

\bibitem[Wen et~al.(2025{\natexlab{a}})Wen, Huang, Zhang, Zhou, Deng, Gong,
  Chen, Ma, and Li]{wen2025open3dhoi}
Boran Wen, Dingbang Huang, Zichen Zhang, Jiahong Zhou, Jianbin Deng, Jingyu
  Gong, Yulong Chen, Lizhuang Ma, and Yong-Lu Li.
\newblock {Reconstructing In-the-Wild Open-Vocabulary Human-Object
  Interactions}.
\newblock In \emph{Proceedings of the IEEE/CVF Conference on Computer Vision
  and Pattern Recognition (CVPR)}, pages 17426--17436, 2025{\natexlab{a}}.

\bibitem[Wen et~al.(2025{\natexlab{b}})Wen, Lu, Wang, Wan, Zhou, Liang, Liu,
  Xiao, Liu, and Li]{wen2025open4dhoi}
Boran Wen, Ye Lu, Sirui Wang, Keyan Wan, Jiahong Zhou, Junxuan Liang, Xinpeng
  Liu, Bang Xiao, Ruiyang Liu, and Yong-Lu Li.
\newblock Efficient and scalable monocular human-object interaction motion
  reconstruction.
\newblock \emph{arXiv preprint arXiv:2512.00960}, 2025{\natexlab{b}}.

\bibitem[Wen et~al.(2025{\natexlab{c}})Wen, Trepte, Aribido, Kautz, Gallo, and
  Birchfield]{wen2025stereo}
Bowen Wen, Matthew Trepte, Joseph Aribido, Jan Kautz, Orazio Gallo, and Stan
  Birchfield.
\newblock {FoundationStereo}: Zero-shot stereo matching.
\newblock In \emph{Proceedings of the IEEE/CVF Conference on Computer Vision
  and Pattern Recognition (CVPR)}, pages 5249--5260, 2025{\natexlab{c}}.

\bibitem[Weng et~al.(2025)Weng, Li, Sobanbabu, Wang, Luo, He, Ramanan, and
  Shi]{weng2025hdmi}
Haoyang Weng, Yitang Li, Nikhil Sobanbabu, Zihan Wang, Zhengyi Luo, Tairan He,
  Deva Ramanan, and Guanya Shi.
\newblock {HDMI: Learning Interactive Humanoid Whole-Body Control from Human
  Videos}.
\newblock \emph{arXiv preprint arXiv:2509.16757}, 2025.

\bibitem[Wiederhold et~al.(2023)Wiederhold, Megyeri, Paris, Banerjee, and
  Banerjee]{wiederhold2023hoh}
Noah Wiederhold, Ava Megyeri, DiMaggio Paris, Sean Banerjee, and
  Natasha~Kholgade Banerjee.
\newblock {{HOH: Markerless Multimodal Human-Object-Human Handover Dataset with
  Large Object Count}}.
\newblock In \emph{Advances in Neural Information Processing Systems
  (NeurIPS)}, pages 68736--68748, 2023.

\bibitem[Wu et~al.(2026)Wu, Birchfield, Rabeti, Chang, and Wen]{wu2026gator}
Qirui Wu, Stan Birchfield, Hesam Rabeti, Angel~X. Chang, and Bowen Wen.
\newblock {GATOR}: Generative and agentic {3D} object reconstruction from
  casual images.
\newblock \emph{arXiv preprint arXiv:2610.11215}, 2026.

\bibitem[Wu et~al.(2019)Wu, Kirillov, Massa, Lo, and
  Girshick]{wu2019detectron2}
Yuxin Wu, Alexander Kirillov, Francisco Massa, Wan-Yen Lo, and Ross Girshick.
\newblock Detectron2.
\newblock \url{https://github.com/facebookresearch/detectron2}, 2019.

\bibitem[Xie et~al.(2022)Xie, Bhatnagar, and Pons-Moll]{xie2022chore}
Xianghui Xie, Bharat~Lal Bhatnagar, and Gerard Pons-Moll.
\newblock {CHORE: Contact, Human and Object REconstruction from a single RGB
  image}.
\newblock In \emph{European Conference on Computer Vision ({ECCV})}.
  {Springer}, 2022.

\bibitem[Xie et~al.(2023)Xie, Bhatnagar, and Pons-Moll]{xie2023vistracker}
Xianghui Xie, Bharat~Lal Bhatnagar, and Gerard Pons-Moll.
\newblock {Visibility Aware Human-Object Interaction Tracking From Single RGB
  Camera}.
\newblock In \emph{Proceedings of the IEEE/CVF Conference on Computer Vision
  and Pattern Recognition (CVPR)}, pages 4757--4768, 2023.

\bibitem[Xie et~al.(2024)Xie, Bhatnagar, Lenssen, and Pons-Moll]{xie2024hdm}
Xianghui Xie, Bharat~Lal Bhatnagar, Jan~Eric Lenssen, and Gerard Pons-Moll.
\newblock {Template Free Reconstruction of Human-object Interaction with
  Procedural Interaction Generation}.
\newblock In \emph{Proceedings of the IEEE/CVF Conference on Computer Vision
  and Pattern Recognition (CVPR)}, pages 10003--10015, 2024.

\bibitem[Xie et~al.(2025)Xie, Lenssen, and Pons-Moll]{xie2025intertrack}
Xianghui Xie, Jan~Eric Lenssen, and Gerard Pons-Moll.
\newblock {InterTrack}: Tracking human object interaction without object
  templates.
\newblock In \emph{Proceedings of the International Conference on 3D Vision
  (3DV)}, pages 1427--1439, 2025.

\bibitem[Xie et~al.(2026)Xie, Wen, Chang, Rabeti, Li, Yuan, Pons-Moll, and
  Birchfield]{xie2026cari4d}
Xianghui Xie, Bowen Wen, Yan Chang, Hesam Rabeti, Jiefeng Li, Ye Yuan, Gerard
  Pons-Moll, and Stan Birchfield.
\newblock {CARI4D: Category Agnostic 4D Reconstruction of Human-Object
  Interaction}.
\newblock In \emph{Proceedings of the IEEE/CVF Conference on Computer Vision
  and Pattern Recognition (CVPR)}, pages 14006--14016, 2026.

\bibitem[Xu et~al.(2025{\natexlab{a}})Xu, Yang, Lin, Xu, Liu, Xu, Zhang, Qin,
  Sheng, Liu, Jin, Yan, Zeng, and Yang]{xu2025intervla}
Liang Xu, Chengqun Yang, Zili Lin, Fei Xu, Yifan Liu, Congsheng Xu, Yiyi Zhang,
  Jie Qin, Xingdong Sheng, Yunhui Liu, Xin Jin, Yichao Yan, Wenjun Zeng, and
  Xiaokang Yang.
\newblock {{Perceiving and Acting in First-Person: A Dataset and Benchmark for
  Egocentric Human-Object-Human Interactions}}.
\newblock In \emph{Proceedings of the IEEE/CVF International Conference on
  Computer Vision (ICCV)}, pages 12535--12548, 2025{\natexlab{a}}.

\bibitem[Xu et~al.(2023)Xu, Li, Wang, and Gui]{xu2023interdiff}
Sirui Xu, Zhengyuan Li, Yu-Xiong Wang, and Liang-Yan Gui.
\newblock {InterDiff}: Generating {3D} human-object interactions with
  physics-informed diffusion.
\newblock In \emph{Proceedings of the IEEE/CVF International Conference on
  Computer Vision (ICCV)}, pages 14928--14940, 2023.

\bibitem[Xu et~al.(2025{\natexlab{b}})Xu, Li, Zhang, Xu, Long, Wang, Lu, Dong,
  Jiang, Gupta, Wang, and Gui]{xu2025interact}
Sirui Xu, Dongting Li, Yucheng Zhang, Xiyan Xu, Qi Long, Ziyin Wang, Yunzhi Lu,
  Shuchang Dong, Hezi Jiang, Akshat Gupta, Yu-Xiong Wang, and Liang-Yan Gui.
\newblock {{InterAct: Advancing Large-Scale Versatile 3D Human-Object
  Interaction Generation}}.
\newblock In \emph{Proceedings of the IEEE/CVF Conference on Computer Vision
  and Pattern Recognition (CVPR)}, pages 7048--7060, 2025{\natexlab{b}}.

\bibitem[Xu et~al.(2025{\natexlab{c}})Xu, Ling, Wang, and
  Gui]{xu2025intermimic}
Sirui Xu, Hung~Yu Ling, Yu-Xiong Wang, and Liang-Yan Gui.
\newblock {InterMimic: Towards Universal Whole-Body Control for Physics-Based
  Human-Object Interactions}.
\newblock In \emph{Proceedings of the IEEE/CVF Conference on Computer Vision
  and Pattern Recognition (CVPR)}, 2025{\natexlab{c}}.

\bibitem[Xu et~al.(2021)Xu, Joo, Mori, and Savva]{xu2021d3dhoi}
Xiang Xu, Hanbyul Joo, Greg Mori, and Manolis Savva.
\newblock {D3D-HOI}: Dynamic {3D} human-object interactions from videos.
\newblock \emph{arXiv preprint arXiv:2108.08420}, 2021.

\bibitem[Yang et~al.(2024)Yang, Niu, Jiang, Zhang, and Huang]{yang2024fhoi}
Jie Yang, Xuesong Niu, Nan Jiang, Ruimao Zhang, and Siyuan Huang.
\newblock {{F-HOI: Toward Fine-grained Semantic-Aligned 3D Human-Object
  Interactions}}.
\newblock In \emph{European Conference on Computer Vision (ECCV)}, pages
  91--110, 2024.

\bibitem[Yang et~al.(2022)Yang, Li, Zhan, Wu, Xu, Liu, and Lu]{yang2022oakink}
Lixin Yang, Kailin Li, Xinyu Zhan, Fei Wu, Anran Xu, Liu Liu, and Cewu Lu.
\newblock {{OakInk: A Large-Scale Knowledge Repository for Understanding
  Hand-Object Interaction}}.
\newblock In \emph{Proceedings of the IEEE/CVF Conference on Computer Vision
  and Pattern Recognition (CVPR)}, pages 20953--20962, 2022.

\bibitem[Yang et~al.(2026{\natexlab{a}})Yang, Huang, Wu, Kanazawa, Abbeel,
  Sferrazza, Liu, Duan, and Shi]{yang2025omniretarget}
Lujie Yang, Xiaoyu Huang, Zhen Wu, Angjoo Kanazawa, Pieter Abbeel, Carmelo
  Sferrazza, C.~Karen Liu, Rocky Duan, and Guanya Shi.
\newblock {OmniRetarget: Interaction-Preserving Data Generation for Humanoid
  Whole-Body Loco-Manipulation and Scene Interaction}.
\newblock In \emph{IEEE International Conference on Robotics and Automation
  (ICRA)}, pages 11691--11698, 2026{\natexlab{a}}.

\bibitem[Yang et~al.(2026{\natexlab{b}})Yang, Kukreja, Pinkus, Sagar, Fan,
  Park, Shin, Cao, Liu, Ugrinovic, Feiszli, Malik, Doll{\'a}r, and
  Kitani]{yang2026sam3dbody}
Xitong Yang, Devansh Kukreja, Don Pinkus, Anushka Sagar, Taosha Fan, Jinhyung
  Park, Soyong Shin, Jinkun Cao, Jiawei Liu, Nicol{\'a}s Ugrinovic, Matt
  Feiszli, Jitendra Malik, Piotr Doll{\'a}r, and Kris Kitani.
\newblock {SAM 3D Body}: Robust full-body human mesh recovery.
\newblock In \emph{Proceedings of the IEEE/CVF Conference on Computer Vision
  and Pattern Recognition (CVPR)}, pages 7209--7219, 2026{\natexlab{b}}.

\bibitem[Yu et~al.(2025)Yu, Liu, Ren, Biswas, Ye, Wu, Majithia, and
  Zeng]{yu2025cusfm}
Jingrui Yu, Jun Liu, Kefei Ren, Joydeep Biswas, Rurui Ye, Keqiang Wu, Chirag
  Majithia, and Di Zeng.
\newblock {CuSfM}: {CUDA}-accelerated structure-from-motion.
\newblock \emph{arXiv preprint arXiv:2510.15271}, 2025.

\bibitem[Zhan et~al.(2024)Zhan, Yang, Zhao, Mao, Xu, Lin, Li, and
  Lu]{zhan2024oakink2}
Xinyu Zhan, Lixin Yang, Yifei Zhao, Kangrui Mao, Hanlin Xu, Zenan Lin, Kailin
  Li, and Cewu Lu.
\newblock {{OAKINK2: A Dataset of Bimanual Hands-Object Manipulation in Complex
  Task Completion}}.
\newblock In \emph{Proceedings of the IEEE/CVF Conference on Computer Vision
  and Pattern Recognition (CVPR)}, pages 445--456, 2024.

\bibitem[Zhang et~al.(2023)Zhang, Luo, Yang, Xu, Wu, Shi, Yu, Xu, and
  Wang]{zhang2023neuraldome}
Juze Zhang, Haimin Luo, Hongdi Yang, Xinru Xu, Qianyang Wu, Ye Shi, Jingyi Yu,
  Lan Xu, and Jingya Wang.
\newblock {NeuralDome: A Neural Modeling Pipeline on Multi-View Human-Object
  Interactions}.
\newblock In \emph{Proceedings of the IEEE/CVF Conference on Computer Vision
  and Pattern Recognition (CVPR)}, pages 8834--8845, 2023.

\bibitem[Zhang et~al.(2024)Zhang, Zhang, Song, Shi, Zhao, Shi, Yu, Xu, and
  Wang]{zhang2024hoim3}
Juze Zhang, Jingyan Zhang, Zining Song, Zhanhe Shi, Chengfeng Zhao, Ye Shi,
  Jingyi Yu, Lan Xu, and Jingya Wang.
\newblock {HOI-M\textsuperscript{3}: Capture Multiple Humans and Objects
  Interaction within Contextual Environment}.
\newblock In \emph{Proceedings of the IEEE/CVF Conference on Computer Vision
  and Pattern Recognition (CVPR)}, pages 516--526, 2024.

\bibitem[Zhang et~al.(2022)Zhang, Bhatnagar, Starke, Guzov, and
  Pons-Moll]{zhang2022couch}
Xiaohan Zhang, Bharat~Lal Bhatnagar, Sebastian Starke, Vladimir Guzov, and
  Gerard Pons-Moll.
\newblock {COUCH: Towards Controllable Human-Chair Interactions}.
\newblock In \emph{European Conference on Computer Vision (ECCV)}, pages
  518--535, 2022.

\bibitem[Zhao et~al.(2024)Zhao, Zhang, Du, Shan, Wang, Yu, Wang, and
  Xu]{zhao2024imhoi}
Chengfeng Zhao, Juze Zhang, Jiashen Du, Ziwei Shan, Junye Wang, Jingyi Yu,
  Jingya Wang, and Lan Xu.
\newblock {I'M HOI: Inertia-aware Monocular Capture of 3D Human-Object
  Interactions}.
\newblock In \emph{Proceedings of the IEEE/CVF Conference on Computer Vision
  and Pattern Recognition (CVPR)}, pages 729--741, 2024.

\bibitem[Zhao et~al.(2025)Zhao, Ze, Wang, Liu, Abbeel, Shi, and
  Duan]{zhao2025resmimic}
Siheng Zhao, Yanjie Ze, Yue Wang, C.~Karen Liu, Pieter Abbeel, Guanya Shi, and
  Rocky Duan.
\newblock {ResMimic: From General Motion Tracking to Humanoid Whole-body
  Loco-Manipulation via Residual Learning}.
\newblock \emph{arXiv preprint arXiv:2510.05070}, 2025.

\bibitem[Zhou et~al.(2019)Zhou, Barnes, Lu, Yang, and Li]{zhou2019continuity}
Yi Zhou, Connelly Barnes, Jingwan Lu, Jimei Yang, and Hao Li.
\newblock On the continuity of rotation representations in neural networks.
\newblock In \emph{Proceedings of the IEEE/CVF Conference on Computer Vision
  and Pattern Recognition (CVPR)}, pages 5745--5753, 2019.

\bibitem[Zhu et~al.(2026)Zhu, Liu, Jain, Li, Noori, Lin, Zhao, Welsh, Verghese,
  Liu, Wang, Da, Luo, Kulkarni, Bhatti, Zhu, Fan, Wen, Xu, Pouya, and
  Chang]{zhu2026learning}
Xinghao Zhu, Zixi Liu, Shalin Jain, Chenran Li, Milad Noori, Michael~Andres
  Lin, Huihua Zhao, John Welsh, Mrinal Verghese, Wei Liu, Tingwu Wang, Xingye
  Da, Zhengyi Luo, Vishal Kulkarni, Naema Bhatti, Yuke Zhu, Linxi Fan, Bowen
  Wen, Danfei Xu, Soha Pouya, and Yan Chang.
\newblock Learning dexterous manipulation using contact wrench guidance from
  human demonstration.
\newblock In \emph{Conference on Robot Learning (CoRL)}, 2026.

\end{thebibliography}
